\documentclass[letterpaper]{article} 
\usepackage[preprint]{aaai2027}  
\usepackage{times}  
\usepackage{helvet}  
\usepackage{courier}  
\usepackage[hyphens]{url}  
\usepackage{graphicx} 
\usepackage{natbib}  
\usepackage{caption} 
\usepackage{algorithm}
\usepackage{algorithmic}
\usepackage{amsmath}
\usepackage{amssymb}
\usepackage{amsfonts}
\usepackage{bm}
\usepackage{isomath}
\usepackage{fixmath}
\usepackage{multirow}
\usepackage{threeparttable}
\usepackage{booktabs}
\usepackage{makecell}
\usepackage[table]{xcolor}
\usepackage{xcolor}

\definecolor{lightgray}{gray}{0.9}
\definecolor{darkgreen}{RGB}{0,130,0}

\usepackage{newfloat}
\usepackage{listings}
\DeclareCaptionStyle{ruled}{labelfont=normalfont,labelsep=colon,strut=off} 
\floatstyle{ruled}
\newfloat{listing}{tb}{lst}{}
\floatname{listing}{Listing}
\title{PLD-Prune: Training-Free Visual Token Reduction via Pseudo-Label-Guided Logit Decomposition}
\author{
Shuai Lyu\textsuperscript{1},
Guoxin Zhang\textsuperscript{1},
Ruiling Gao\textsuperscript{2},
Sihao He\textsuperscript{1},\\
Ping Zong\textsuperscript{1},
Zhonghong Ou\textsuperscript{3}\thanks{Corresponding author.},
Yifan Zhu\textsuperscript{1}
}
\affiliations{
\textsuperscript{1}Beijing University of Posts and Telecommunications, Beijing, China\\
\textsuperscript{2}Shanghai University, Shanghai, China\\
\textsuperscript{3}State Key Laboratory of Networking and Switching Technology, 
Beijing University of Posts and Telecommunications, Beijing, China\\    
\{Lxb\_savior, zhonghong.ou, yifan\_zhu\}@bupt.edu.cn
}

\begin{document}

\maketitle

\begin{abstract}
Vision-language models (VLMs) typically encode images into hundreds or thousands of visual tokens, whose substantial redundancy incurs considerable computation and memory overhead during LLM inference. Existing training-free token pruning methods mainly rely on saliency, vision-text similarity, or attention weights. However, these signals may not reliably identify visual evidence aligned with the model's answer prediction. We propose PLD-Prune, a training-free visual token pruning method that selects compact yet informative visual evidence for efficient VLM inference. We first construct a compact candidate set through Salient Region Anchoring and Diverse Evidence Complementation, which reduces spatial collapse and semantic redundancy among the retained tokens. We then introduce Pseudo-label Logit Decomposition (PLD) to measure the positive direct logit support routed through each visual-token position toward an intermediate pseudo-label, enabling answer-aware selection without an extra forward pass. Experiments on LLaVA-1.5-7B, LLaVA-NeXT-7B, and Qwen3-VL-8B show that PLD-Prune consistently achieves the best average performance across benchmarks.
\end{abstract}

\begin{links}
    \link{Code}{https://github.com/ShuaiLyu0110/PLD-Prune}
\end{links}

\section{Introduction}
In vision-language models (VLMs), each image is typically encoded into a large number of visual tokens, which are then processed together with text tokens by a large language model (LLM) for cross-modal reasoning~\cite{BLIP-2,wang2025internvl35,li2024minigemini}. Although dense visual tokens help preserve fine-grained visual information~\cite{lillava,Qwen2.5-VL}, they usually also contain substantial redundancy, and therefore significantly increase the computation and memory overhead during model inference~\cite{bolya2022tome,qian2026swiftvlm}. As a result, visual token processing becomes a major bottleneck for efficient VLM inference.

\begin{figure}[bht!]
    \centerline{\includegraphics[width=\columnwidth]{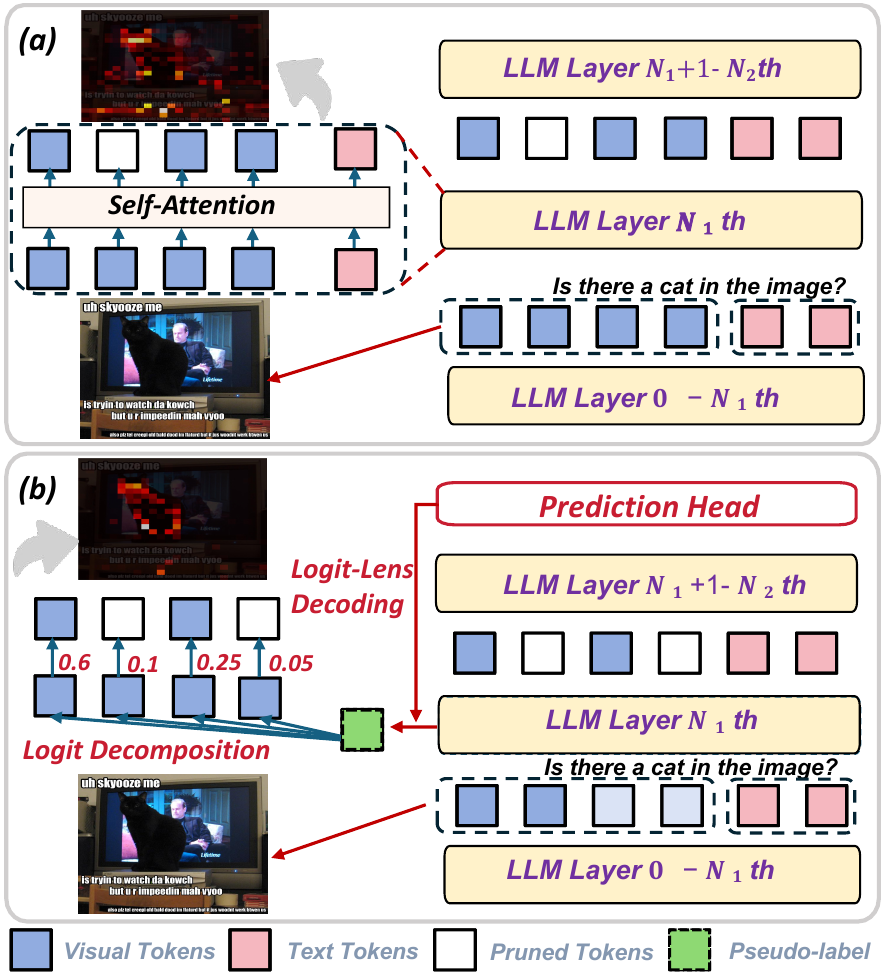}}
    \caption{
    \textbf{Comparison of visual token pruning paradigms.} (a) Text-to-vision attention may retain spatially concentrated, redundant tokens. (b) PLD-Prune decodes an intermediate pseudo-label and ranks visual tokens by supportive direct contributions to its logit through source positions.}
    \label{fig:intro-diff}
\end{figure}

Existing visual token pruning methods can be categorized into pre-LLM and in-LLM approaches based on the pruning stage. Pre-LLM methods compress visual tokens immediately after visual encoding, reducing subsequent LLM computation. However, they typically rely on visual saliency or token similarity and do not explicitly account for the specific query or the answer-generation process~\cite{shang2025llava, yang2025visionzip, alvar2025divprune}. In-LLM methods instead exploit text-to-vision attention to estimate the task relevance of visual tokens, thereby retaining the tokens most relevant to the task~\cite{chen2024image, xing2025pyramiddrop}.

\begin{figure}[h]
    \centerline{\includegraphics[width=\columnwidth]{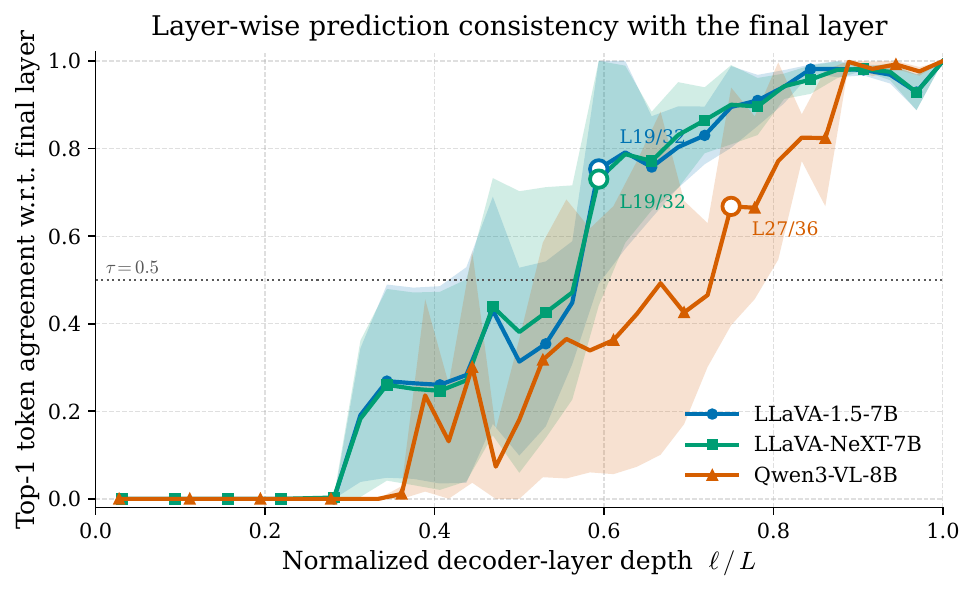}}
    \caption{\textbf{Observations on layer-wise prediction consistency with the final layer.} For each decoder layer $\ell$, we report the fraction of samples whose top-1 predicted token matches that of the final decoder layer $L$.}
    \label{fig:layer_consistency}
\end{figure}

Nevertheless, text-to-vision attention does not reveal how information routed through each visual-token position supports the model's current prediction. As shown in Fig.~\ref{fig:intro-diff}(a), attention-based methods tend to retain neighboring tokens clustered around a few highly salient regions, which narrows spatial coverage and leaves considerable redundancy. As a result, they favor visual tokens with high text-to-vision attention rather than those with strong source-routed support for the intermediate pseudo-label logit.

Motivated by this observation, we investigate how visual tokens relate to answer prediction in VLMs. Specifically, we apply the pretrained prediction head to the hidden states of different intermediate LLM layers, decoding each layer into a vocabulary distribution, and compare its top-1 token with the final-layer prediction. As shown in Fig.~\ref{fig:layer_consistency}, the agreement with the final-layer top-1 prediction is low and unstable in shallow decoder layers but increases substantially toward middle-to-late layers. This trend is consistent across the three evaluated VLMs, although Qwen3-VL exhibits stronger middle-layer fluctuations. These results support using the intermediate top-1 token as a semantic proxy for the current prediction and provide empirical guidance for selecting the decoder layer at which pruning is applied.

Based on this analysis, we propose PLD-Prune, a training-free visual token pruning method built on pseudo-label logit decomposition. As shown in Fig.~1(b), we take the top-1 token decoded at a middle-to-late LLM layer as a pseudo-label and rank visual tokens by the supportive direct contributions routed through their source positions to its logit. Since pruning only at these layers leaves redundant tokens to be processed by the early decoder layers, we introduce a spatially aware selection strategy at the visual-encoder stage. It anchors salient regions using shallow-layer visual attention and adds complementary evidence based on deep-layer feature novelty, narrowing the candidate set before LLM decoding.

\section{Related Work}

\noindent\textbf{Text-agnostic Pruning.}
Most of these methods compress visual tokens according to their intrinsic saliency, similarity, or diversity. VisionZip~\cite{yang2025visionzip} retains salient tokens using attention scores from the visual encoder and merges the remaining similar tokens. VisPruner~\cite{zhang2025vispruner} considers both visual importance and token redundancy, whereas DivPrune~\cite{alvar2025divprune} preserves complementary visual information by maximizing diversity in the feature space. However, these methods may prune visually less salient tokens that still contain task-relevant information, as they do not explicitly consider the textual query.

\noindent\textbf{Text-aware Pruning.} Text-aware methods exploit textual information or cross-modal interactions within the LLM to estimate the task relevance of visual tokens. FastV~\cite{chen2024image} prunes visual tokens based on text-to-vision attention in shallow LLM layers, while PyramidDrop~\cite{xing2025pyramiddrop} progressively reduces the number of visual tokens as the decoder depth increases. SparseVLM~\cite{zhang2024sparsevlm} performs adaptive layer-wise pruning according to the redundancy of the text-to-vision attention matrix. VScan~\cite{zhang2025vscan} combines global-local selection during visual encoding with intermediate-layer LLM pruning, compressing visual tokens based on textual relevance. In contrast, PLD-Prune ranks visual tokens by their source-wise direct contributions to the pseudo-label logit, rather than visual saliency or text-to-vision attention.

\section{Preliminaries}
\paragraph{Transformer Attention Decomposition.}
Let $\{\mathbf{h}_{q}^{0}\}_{q=1}^{T}$ denote the input
representations of a length-$T$ sequence. At decoder layer
$r\in\{1,\ldots,L\}$, the hidden state at position $q$ is
updated through residual connections:\footnote{ In Qwen3-VL, DeepStack features are injected only into visual-token positions. Since PLD is applied at the last text position $T$, Eq.~\eqref{eq:transformer_update} remains valid at the target position.}
\begin{equation}
    \mathbf{h}_{q}^{r}
    =
    \mathbf{h}_{q}^{r-1}
    +
    \mathbf{A}_{q}^{r}
    +
    \mathbf{F}_{q}^{r},
    \label{eq:transformer_update}
\end{equation}
where $\mathbf{A}_{q}^{r}$ and $\mathbf{F}_{q}^{r}$ are the
self-attention and FFN updates, respectively. The final logits
are
$\mathbf{o}_{q}^{L}
=
\mathbf{W}_{U}
\operatorname{LN}_{\mathrm{final}}(\mathbf{h}_{q}^{L})$.

For head $h$, the attention weight from query position $q$
to source position $i$ is
\begin{equation}
    \alpha_{q\rightarrow i}^{(r,h)}
    =
    \operatorname{softmax}_{i}
    \left(
        \frac{
        \mathbf{q}_{q}^{(r,h)\top}
        \mathbf{k}_{i}^{(r,h)}
        }{\sqrt{d/H}}
    \right),
    \label{eq:attention_weight}
\end{equation}
where $\mathbf{q}_{q}^{(r,h)}$ and
$\mathbf{k}_{i}^{(r,h)}$ are the standard query and key
projections of the normalized residual stream. The
self-attention update can then be decomposed over source
positions as
\begin{equation}
    \mathbf{A}_{q}^{r}
    =
    \sum_{i=1}^{T}
    \underbrace{
    \sum_{h=1}^{H}
    \alpha_{q\rightarrow i}^{(r,h)}
    \mathbf{W}_{O}^{(r,h)}
    \mathbf{W}_{V}^{(r,h)}
    \operatorname{LN}
    \left(\mathbf{h}_{i}^{r-1}\right)
    }_{
        \mathbf{A}_{q\leftarrow i}^{r}
    } .
    \label{eq:attention_decomp}
\end{equation}
Thus,
$\mathbf{A}_{q}^{r}
=
\sum_{i=1}^{T}\mathbf{A}_{q\leftarrow i}^{r}$
is an exact source-wise decomposition of the self-attention
update.

\paragraph{Exact Logit Reconstruction.}
For vocabulary token $v$, let
$\mathbf{e}_{v}=\mathbf{W}_{U}[v,:]^{\top}$.
For RMSNorm-based LLMs, we absorb the final normalization into the logit direction:
\begin{equation}
    \widetilde{\mathbf{e}}_{q,v}^{(\ell)}
    :=
    \frac{
        \boldsymbol{\gamma}\odot\mathbf{e}_{v}
    }{
        \sqrt{
            \|\mathbf{h}_{q}^{\ell}\|_{2}^{2}/d+\epsilon
        }
    },
\label{eq:normalized_logit_direction}
\end{equation}

\begin{figure}[h]
  \begin{center}
    \centerline{\includegraphics[width=\columnwidth]{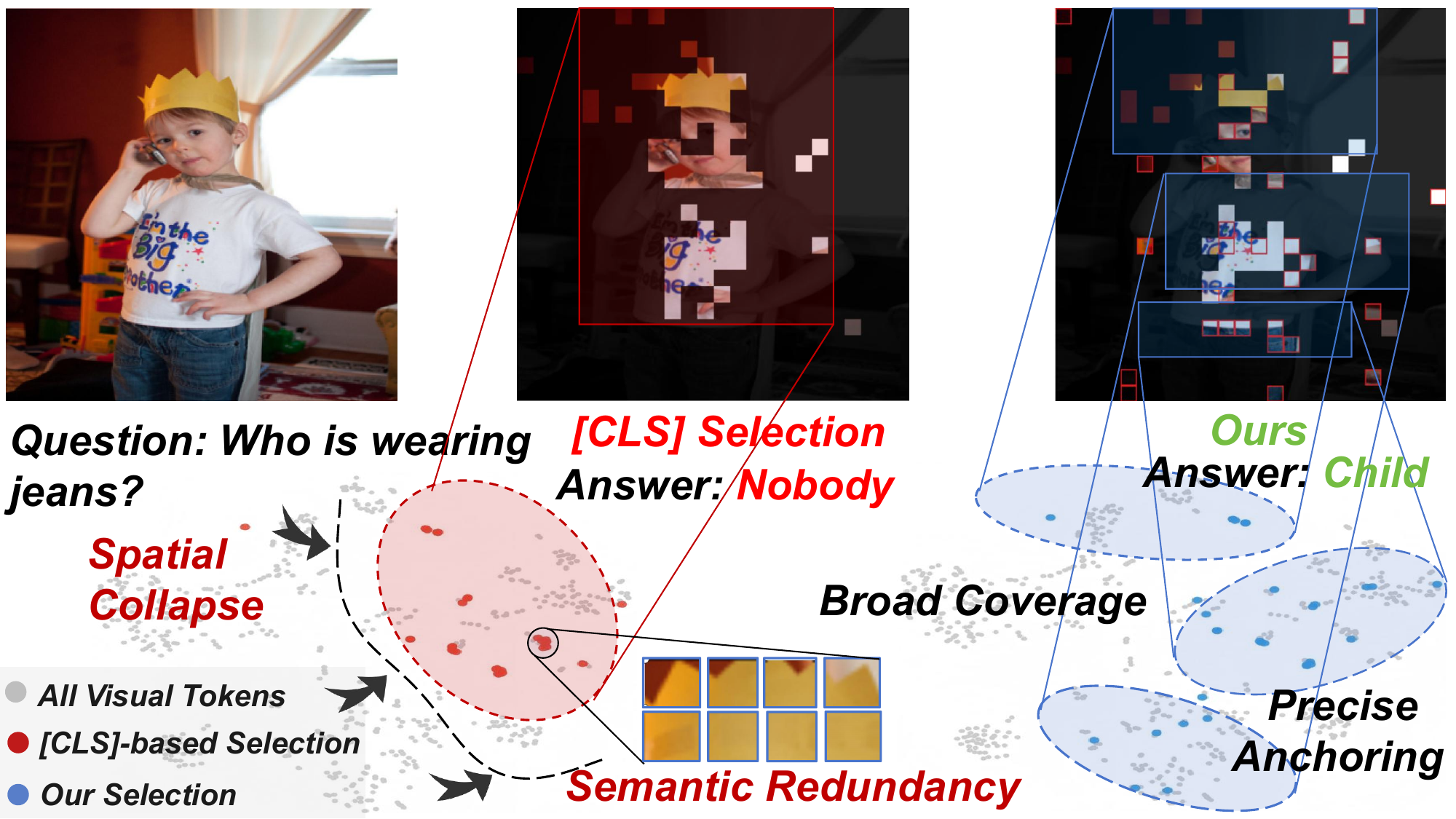}}
    \caption{\textbf{Comparison of visual-token selection strategies at the visual encoding stage.} \texttt{[CLS]}-based selection concentrates tokens in a few regions, causing spatial collapse and semantic redundancy, whereas our selection spreads tokens across regions to preserve diverse visual evidence.}
    \label{fig:ve-diff}
  \end{center}
\end{figure}

where $\boldsymbol{\gamma}$ is the RMSNorm scale.
Using Eqs.~\eqref{eq:transformer_update}
and~\eqref{eq:attention_decomp}, the layer-$\ell$ logit can be
exactly decomposed as
\begin{equation}
    o_{q,v}^{(\ell)}
    =
    \underbrace{
    \left\langle
        \widetilde{\mathbf{e}}_{q,v}^{(\ell)},
        \mathbf{h}_{q}^{0}
        +
        \sum_{r=1}^{\ell}\mathbf{F}_{q}^{r}
    \right\rangle
    }_{R_{q,v}^{(\ell)}}
    +
    \sum_{i=1}^{T}
    \underbrace{
    \left\langle
        \widetilde{\mathbf{e}}_{q,v}^{(\ell)},
        \sum_{r=1}^{\ell}\mathbf{A}_{q\leftarrow i}^{r}
    \right\rangle
    }_{c_{q\leftarrow i}^{(\leq\ell)}(v)} .
    \label{eq:complete_logit_decomp}
\end{equation}
Here, $R_{T,v}^{(\ell)}$ collects the input-residual and FFN terms, while $c_{T\leftarrow i}^{(\leq\ell)}(v)$ denotes the direct logit term routed through source position $i$. These terms exactly reconstruct the layer-$\ell$ logit, but each source-wise term reflects algebraic routing rather than complete or causal attribution to its input token.

\section{Method} 
Pruning only within the LLM at intermediate layers leaves redundant visual tokens in earlier decoder layers. We therefore first select a compact set of $K \ll N$ candidate tokens in the visual encoder (VE), followed by answer-aware pruning within the LLM. In the VE, existing visual-token pruning methods typically use deep-layer \texttt{[CLS]}-to-patch attention as a saliency signal. However, this signal neither promotes broad spatial coverage nor reduces semantic redundancy. As shown in Fig.~\ref{fig:ve-diff}, it leads to two limitations. \textit{Spatial Collapse.} Selected tokens cluster in a few salient regions, leaving others underrepresented. \textit{Semantic Redundancy.} Neighboring tokens often encode overlapping information and thus provide little additional evidence.

\paragraph{Salient Region Anchoring.}
This stage anchors critical visual evidence at a shallow VE layer $\ell_x$. We partition the image patch grid into $M$ non-overlapping regions $\{G_m\}_{m=1}^{M}$, where $G_m$ denotes the set of visual tokens in region $m$. Let $\alpha_i^{\ell_x}$ denote the attention weight from the \texttt{[CLS]} token to visual token $i$. For Qwen2.5-VL and Qwen3-VL, which do not include a \texttt{[CLS]} token, token saliency is instead measured by the average attention each visual token receives from the others. For each region $\mathcal{G}_m$, we compute its saliency score $s_m$ and normalized weight $\rho_m$ as
\begin{equation}
    s_m = \sum_{i:\, v_i\in \mathcal{G}_m} \alpha_i^{\ell_x},
    \qquad
    \rho_m =
    \frac{s_m}
    {\sum_{j=1}^{M} s_j}.
    \label{eq:grid_saliency}
\end{equation}

To avoid over-concentrating the selected tokens in a few salient regions, we first reserve one token for each region to ensure baseline spatial coverage. The remaining budget is then allocated according to the normalized saliency weight $\rho_m$, so that the number of tokens assigned to region $m$ is
\begin{equation}
  k_m = 1 + \left\lfloor (K_1 - M) \rho_m \right\rfloor ,
\label{eq:grid_quota}
\end{equation}
where $K_1$ is the token budget of this stage and $K_1 \ge M$. Since the floor operation may leave slots unused, we assign the residual slots to the regions with the largest fractional parts, ensuring $\sum_{m=1}^{M} k_m = K_1$. We then select the top-$k_m$ visual tokens within each region to form the anchor set:
\begin{equation}
    \mathcal{L}
    =
    \bigcup_{m=1}^{M}
    \operatorname{TopK}_{i\in\mathcal{G}_m}(\alpha_i^{\ell_x}, k_m),
    \label{eq:visual_anchor_set}
\end{equation}
where $\operatorname{TopK}_{i\in\mathcal{G}_m}(\alpha_i^{\ell_x}, k_m)$ denotes the local top-$k_m$ selection within region $\mathcal{G}_m$.

\begin{figure*}[bht!]
\centering
\includegraphics[width=\textwidth]{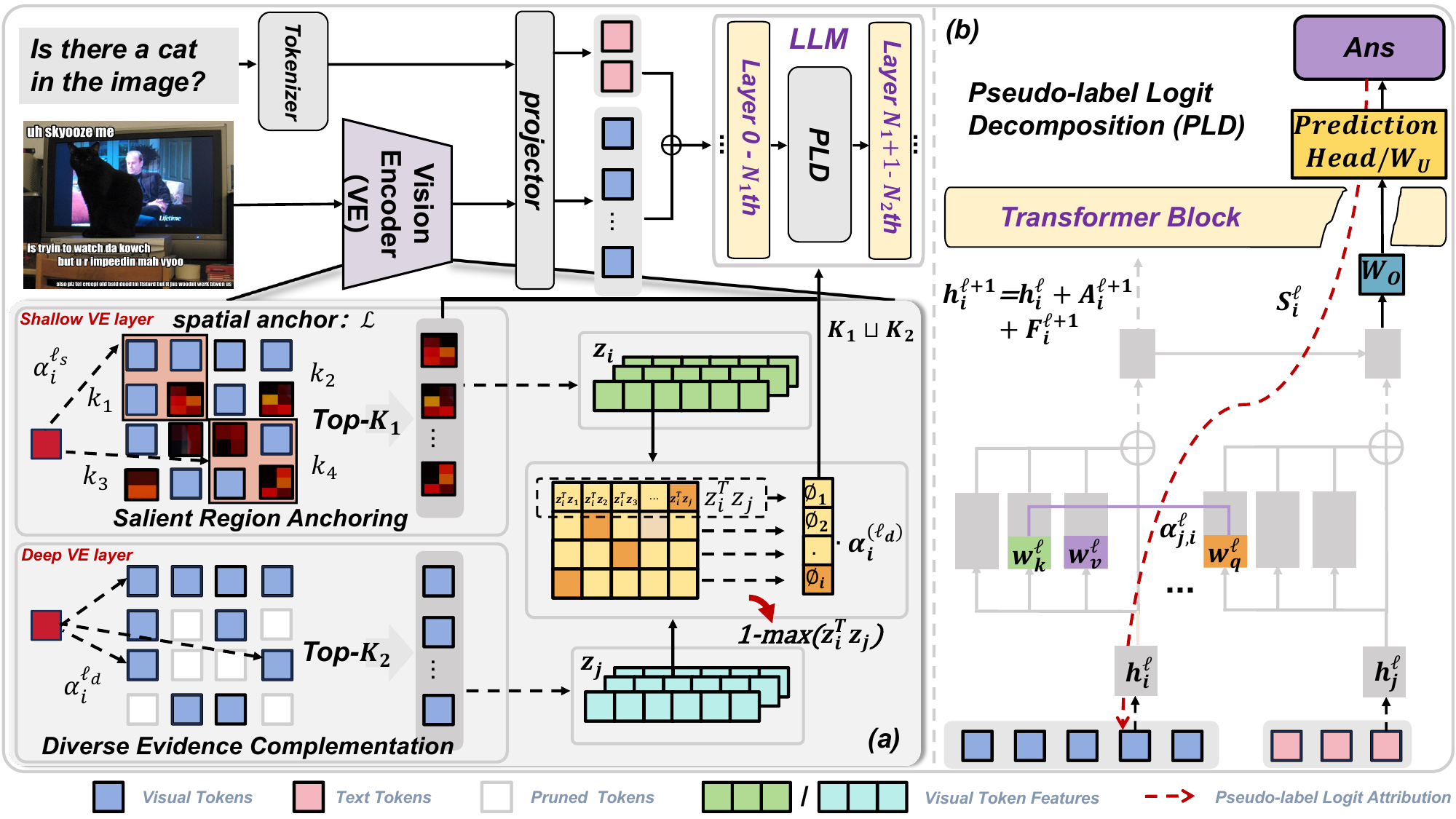}
\caption{\textbf{Overview of our method.} (a) Our token selection pipeline anchors salient regions using a shallow VE layer (Salient Region Anchoring) and adds complementary tokens using a deep VE layer (Diverse Evidence Complementation), then combines the two selections into the retained set. (b) Pseudo-label Logit Decomposition uses the frozen prediction head to rank visual tokens by their source-routed support for the intermediate pseudo-label logit, enabling answer-aware pruning in the LLM.}
\label{fig:pipeline}
\end{figure*}

\paragraph{Diverse Evidence Complementation.}
The anchor set $\mathcal{L}$ selects locally salient visual tokens, but it may miss tokens that provide complementary global evidence. To address this limitation, we further use information from a deep VE layer $\ell_y$. Here, $\alpha_i^{\ell_y}$ denotes the attention weight from the
\texttt{[CLS]} token to visual token $i$, and
$\mathbf{z}_i\in\mathbb{R}^{d}$ denotes the feature vector of
visual token $i$. We first $\ell_2$-normalize all feature vectors
such that $\|\mathbf{z}_i\|_2=1$. For each unselected visual token
$i\notin\mathcal{L}$, we define its novelty score as
\begin{equation}
    r_i
    =
    1
    -
    \max_{j\in\mathcal{L}}
    \mathbf{z}_i^{\top}\mathbf{z}_j ,
    \label{eq:novelty_score}
\end{equation}
 where $\mathbf{z}_i^{\top}\mathbf{z}_j$ denotes the cosine similarity between two visual tokens. Thus, $r_i$ measures how distinct token $i$ is from the anchor set, where a larger value indicates a token that is less similar to the already selected tokens. We then combine this novelty score with the deep-layer attention to obtain the second-round score:
\begin{equation}
    q_i = \alpha_i^{\ell_y} \cdot r_i .
    \label{eq:second_round_score}
\end{equation}

Unlike prior studies that merge visual tokens, we keep the top-$K_2$ tokens ranked by $q_i$ as the final candidate set:
\begin{equation}
    \mathcal{S}
    =
    \mathcal{L}
    \cup
    \operatorname{TopK}_{i\notin\mathcal{L}}(q_i, K_2),
    \qquad
    K_1 + K_2 = K .
    \label{eq:final_candidate_set}
\end{equation}
The resulting candidate set $\mathcal{S}$ combines region-level saliency with feature diversity, improving evidence coverage and reducing redundancy, as illustrated in Fig.~\ref{fig:ve-diff}.

\begin{table*}[bht!]
\centering
\small
\setlength{\tabcolsep}{3.5pt}
\renewcommand{\arraystretch}{1.25}

\begin{threeparttable}

\begin{tabular*}{\textwidth}{
@{\extracolsep{\fill}}lcccccccccccc@{}}
\Xhline{1pt}

\multirow{2}{*}{\textbf{Method}}
& \multicolumn{6}{c}{\textbf{General Visual Understanding}}
& \multicolumn{5}{c}{\textbf{Comprehensive Reasoning \& Robustness}}
& \multirow{2}{*}{
    \makecell{\textbf{Theor.}\\\textbf{FLOPs (T)}}} \\
\cmidrule(lr){2-7}
\cmidrule(lr){8-12}

& \textbf{GQA}
& \textbf{VQA}$^{\text{V2}}$
& \textbf{VQA}$^{\text{Text}}$
& \textbf{VizWiz}
& \textbf{SEED}
& \textbf{Avg.}
& \textbf{MMB}
& \textbf{MME}
& \textbf{POPE}
& \textbf{SQA}$^{\text{IMG}}$
& \textbf{Avg.}
& \\
\Xhline{1pt}

\rowcolor{lightgray}
\multicolumn{13}{c}{
\textit{Upper Bound, 576 Visual Tokens (100\%)}} \\

Vanilla
& 61.9
& 78.5
& 58.2
& 50.1
& 58.6
& 100\%
& 64.7
& 1862
& 85.9
& 69.5
& 100\%
& 3.817 \\
\hline

\rowcolor{lightgray}
\multicolumn{13}{c}{
\textit{Retain 192 Visual Tokens on Average
($\downarrow$ 66.7\%)}} \\

FastV$^\dagger$
& 52.7
& 67.1
& 52.5
& 50.8
& 54.0
& 90.9\%
& 61.2
& 1612
& 64.8
& 67.3
& 88.4\%
& 1.253 \\
\hline

SparseVLM
& 57.6
& 75.6
& 56.1
& 50.0$^\dagger$
& 55.8$^\dagger$
& 96.2\%
& 62.5
& 1721
& 83.6
& \textbf{69.1}
& 96.4\%
& 1.253 \\
\hline

PyramidDrop
& 57.3
& 75.1$^\dagger$
& 56.5
& 51.1$^\dagger$
& 57.2$^\dagger$
& 97.0\%
& 63.3
& 1797
& 82.3$^\dagger$
& 69.0$^\dagger$
& 97.4\%
& 1.253 \\
\hline

VisionZip
& 59.3
& 76.8
& 57.3
& 50.5$^\dagger$
& 56.4
& 97.8\%
& 63.0
& 1783
& 85.3
& 68.9
& 97.9\%
& 1.253 \\
\hline

VScan
& 60.6
& 77.8
& 57.7
& 50.4
& 56.7$^\dagger$
& 98.7\%
& 63.9
& \textbf{1806}
& 86.2
& 68.6
& 98.7\%
& 1.253 \\
\hline

\multirow{2}{*}{\textbf{Ours}}
& \textbf{61.0}
& \textbf{78.4}
& \textbf{58.4}
& \textbf{51.3}
& \textbf{58.3}
&
& \textbf{64.4}
& \textbf{1798}
& \textbf{87.0}
& \textbf{69.1}
&
& \multirow{2}{*}{1.253} \\

& \textcolor[HTML]{00B894}{\textbf{98.5\%}}
& \textcolor[HTML]{00B894}{\textbf{99.9\%}}
& \textcolor[HTML]{00B894}{\textbf{100.3\%}}
& \textcolor[HTML]{00B894}{\textbf{102.4\%}}
& \textcolor[HTML]{00B894}{\textbf{99.5\%}}
& \textcolor[HTML]{00B894}{\textbf{100.1\%}}
& \textcolor[HTML]{00B894}{\textbf{99.5\%}}
& \textcolor[HTML]{00B894}{\textbf{96.6\%}}
& \textcolor[HTML]{00B894}{\textbf{101.3\%}}
& \textcolor[HTML]{00B894}{\textbf{99.4\%}}
& \textcolor[HTML]{00B894}{\textbf{99.2\%}}
& \\
\hline

\rowcolor{lightgray}
\multicolumn{13}{c}{
\textit{Retain 128 Visual Tokens on Average
($\downarrow$ 77.8\%)}} \\

FastV$^\dagger$
& 49.6
& 61.8
& 50.6
& 51.3
& 52.6
& 87.6\%
& 56.1
& 1490
& 59.6
& 60.2
& 80.7\%
& 0.833 \\
\hline

SparseVLM
& 56.0
& 73.8
& 54.9
& 51.0$^\dagger$
& 53.4$^\dagger$
& 94.3\%
& 60.0
& 1696
& 80.5
& 67.1
& 93.5\%
& 0.833 \\
\hline

PyramidDrop
& 57.1
& 72.9$^\dagger$
& 56.6
& 51.0$^\dagger$
& 56.2$^\dagger$
& 96.0\%
& 61.6
& 1761
& 82.3$^\dagger$
& 68.4
& 96.0\%
& 0.833 \\
\hline

VisionZip
& 57.6
& 75.6
& 56.8
& 51.2$^\dagger$
& 54.9
& 96.6\%
& 62.0
& 1762
& 83.2
& 68.9
& 96.6\%
& 0.833 \\
\hline

VScan
& 59.8
& 77.1
& 57.3
& \textbf{51.7}
& 55.4$^\dagger$
& 98.2\%
& 63.0
& \textbf{1792}
& 86.1
& 68.9
& 98.2\%
& 0.833 \\
\hline

\multirow{2}{*}{\textbf{Ours}}
& \textbf{60.3}
& \textbf{78.2}
& \textbf{58.2}
& \textbf{51.4}
& \textbf{57.5}
&
& \textbf{64.0}
& \textbf{1788}
& \textbf{86.6}
& \textbf{69.4}
&
& \multirow{2}{*}{0.833} \\

& \textcolor[HTML]{00B894}{\textbf{97.4\%}}
& \textcolor[HTML]{00B894}{\textbf{99.6\%}}
& \textcolor[HTML]{00B894}{\textbf{100.0\%}}
& \textcolor[HTML]{00B894}{\textbf{102.6\%}}
& \textcolor[HTML]{00B894}{\textbf{98.1\%}}
& \textcolor[HTML]{00B894}{\textbf{99.6\%}}
& \textcolor[HTML]{00B894}{\textbf{98.9\%}}
& \textcolor[HTML]{00B894}{\textbf{96.0\%}}
& \textcolor[HTML]{00B894}{\textbf{100.8\%}}
& \textcolor[HTML]{00B894}{\textbf{99.9\%}}
& \textcolor[HTML]{00B894}{\textbf{98.9\%}}
& \\
\hline

\rowcolor{lightgray}
\multicolumn{13}{c}{
\textit{Retain 64 Visual Tokens on Average
($\downarrow$ 88.9\%)}} \\

FastV$^\dagger$
& 46.1
& 55.0
& 47.8
& 50.8
& 51.3
& 83.1\%
& 48.0
& 1256
& 48.0
& 51.1
& 67.8\%
& 0.415 \\
\hline

SparseVLM
& 52.7
& 68.2
& 51.8
& 49.6$^\dagger$
& 51.1$^\dagger$
& 89.4\%
& 56.2
& 1505
& 75.1
& 62.2
& 86.2\%
& 0.415 \\
\hline

PyramidDrop
& 47.5
& 69.2$^\dagger$
& 50.6
& 50.7$^\dagger$
& 53.0$^\dagger$
& 88.7\%
& 58.8
& 1561
& 55.9$^\dagger$
& 69.2$^\dagger$
& 84.8\%
& 0.415 \\
\hline

VisionZip
& 55.1
& 72.4
& 55.5
& 51.9$^\dagger$
& 52.2
& 93.9\%
& 60.1
& 1690
& 77.0
& 69.0
& 93.1\%
& 0.415 \\
\hline

VScan
& 58.3
& 75.4
& 55.6
& 51.8
& 52.6$^\dagger$
& 95.8\%
& 62.1
& 1698
& 85.0
& 69.1
& 96.4\%
& 0.415 \\
\hline

\multirow{2}{*}{\textbf{Ours}}
& \textbf{58.5}
& \textbf{76.9}
& \textbf{57.2}
& \textbf{54.3}
& \textbf{55.3}
&
& \textbf{63.0}
& \textbf{1752}
& \textbf{86.4}
& \textbf{69.8}
&
& \multirow{2}{*}{0.415} \\

& \textcolor[HTML]{00B894}{\textbf{94.5\%}}
& \textcolor[HTML]{00B894}{\textbf{98.0\%}}
& \textcolor[HTML]{00B894}{\textbf{98.3\%}}
& \textcolor[HTML]{00B894}{\textbf{108.4\%}}
& \textcolor[HTML]{00B894}{\textbf{94.4\%}}
& \textcolor[HTML]{00B894}{\textbf{98.7\%}}
& \textcolor[HTML]{00B894}{\textbf{97.4\%}}
& \textcolor[HTML]{00B894}{\textbf{94.1\%}}
& \textcolor[HTML]{00B894}{\textbf{100.6\%}}
& \textcolor[HTML]{00B894}{\textbf{100.4\%}}
& \textcolor[HTML]{00B894}{\textbf{98.1\%}}
& \\

\bottomrule
\end{tabular*}

\caption{
\textbf{Performance comparisons on LLaVA-1.5-7B under different visual-token budgets.} Avg. columns show mean performance relative to Vanilla across reported benchmarks. Theoretical FLOPs are budget-normalized estimates based on average retained visual tokens.
$^\dagger$ denotes results reproduced using official code.}
\label{tab:llava}

\end{threeparttable}
\end{table*}

\paragraph{Pseudo-label Logit Decomposition.}
After VE-side redundancy reduction, the retained $K$ visual
tokens are processed together with the text tokens by the
language model. At a selected middle-to-late decoder layer
$\ell$, we reassess the candidate visual tokens according to
the cumulative attention contributions routed through their
source positions along the current prediction direction.

Due to causal self-attention, the hidden state at the last text
position $T$ aggregates information from all preceding visual
and textual positions. We apply the frozen prediction head to the layer-$\ell$ hidden state and take its top-1 next-token prediction as the pseudo-label:
\begin{equation}
    \hat{y}
    =
    \arg\max_{y\in\mathcal{V}}
    o_{T,y}^{(\ell)},
    \qquad
    \mathbf{o}_{T}^{(\ell)}
    =
    \mathbf{W}_{U}
    \operatorname{LN}_{\mathrm{final}}
    \left(\mathbf{h}_{T}^{\ell}\right).
    \label{eq:pseudo_label}
\end{equation}
This pseudo-label serves as an online proxy for the current
next-token prediction rather than the complete semantics of a
multi-token answer. Following Eq.~\eqref{eq:complete_logit_decomp}, the pseudo-label logit admits the exact decomposition
\begin{equation}
    o_{T,\hat{y}}^{(\ell)}
    =
    R_{T,\hat{y}}^{(\ell)}
    +
    \sum_{i=1}^{T}
    c_{T\leftarrow i}^{(\leq\ell)}(\hat{y}),
    \label{eq:pseudo_label_logit_decomp}
\end{equation}
where
\begin{equation}
    c_{T\leftarrow i}^{(\leq\ell)}(\hat{y})
    =
    \sum_{r=1}^{\ell}
    \left\langle
    \widetilde{\mathbf{e}}_{T,\hat{y}}^{(\ell)},
    \mathbf{A}_{T\leftarrow i}^{r}
    \right\rangle
    \label{eq:source_logit_contribution}
\end{equation}
is the cumulative signed contribution routed through source
position $i$, and
$\widetilde{\mathbf{e}}_{T,\hat{y}}^{(\ell)}$ is the
RMSNorm-adjusted logit direction defined in
Eq.~\eqref{eq:normalized_logit_direction}.

For each candidate visual token $i \in \mathcal{S}$, this source-wise term measures the signed direct contribution routed through its position to the layer-$\ell$ pseudo-label logit, and we use its positive component as the saliency score:
\begin{equation}
    s_{i}^{(\leq\ell)}
    =
    \left[
    c_{T\leftarrow i}^{(\leq\ell)}(\hat{y})
    \right]_{+}.
    \label{eq:pld_score}
\end{equation}
The final retained set is
\begin{equation}
    \mathcal{S}_{\mathrm{final}}
    =
    \operatorname{TopK}_{i\in\mathcal{S}}
    \left(
    s_{i}^{(\leq\ell)},
    K_{\mathrm{pred}}
    \right),
    \label{eq:pld_selection}
\end{equation}
where $K_{\mathrm{pred}}$ denotes the number of visual tokens retained for subsequent decoder layers. The source-wise terms and the remainder $R_{T,\hat{y}}^{(\ell)}$ exactly reconstruct the layer-$\ell$ pseudo-label logit. In PLD, a visual token's score reflects only the supportive direct-logit signal routed through its source position.

\begin{table*}[bht!]
\centering
\small
\setlength{\tabcolsep}{3.5pt}
\renewcommand{\arraystretch}{1.25}

\begin{tabular*}{\textwidth}{@{\extracolsep{\fill}}lccccccccccc@{}}
\Xhline{1pt}
\multirow{2}{*}{\textbf{Method}}
& \multicolumn{5}{c}{\textbf{General Visual Understanding}}
& \multicolumn{5}{c}{\textbf{Comprehensive Reasoning \& Robustness}}
& \multirow{2}{*}{\makecell{\textbf{Theor.}\\\textbf{FLOPs (T)}}} \\
\cmidrule(lr){2-6}
\cmidrule(lr){7-11}

& \textbf{GQA}
& \textbf{VQA}$^{\text{V2}}$
& \textbf{VQA}$^{\text{Text}}$
& \textbf{VizWiz}
& \textbf{Avg.}
& \textbf{MMB}
& \textbf{MME}
& \textbf{POPE}
& \textbf{SQA}$^{\text{IMG}}$
& \textbf{Avg.}
& \\
\Xhline{1pt}

\rowcolor{lightgray}
\multicolumn{12}{c}{
\textit{Upper Bound, 2,880 Visual Tokens (100\%)}} \\

Vanilla
& 64.2
& 81.8
& 61.3
& 57.6
& 100\%
& 67.4
& 1851
& 86.5
& 70.1
& 100\%
& 20.825 \\
\hline

\rowcolor{lightgray}
\multicolumn{12}{c}{
\textit{Retain 320 Visual Tokens on Average
($\downarrow$ 88.9\%)}} \\

PyramidDrop
& 56.4
& 73.5$^\dagger$
& 54.4
& 54.1$^\dagger$
& 90.1\%
& 63.4
& 1663
& 77.6$^\dagger$
& 67.5
& 92.5\%
& 2.099 \\
\hline

VisionZip
& 59.3
& 76.2
& 58.9
& 53.6$^\dagger$
& 93.7\%
& 63.1
& 1702
& 82.1$^\dagger$
& 67.3
& 94.1\%
& 2.099 \\
\hline

VScan
& 60.7
& 77.1
& 58.0
& 53.8
& 94.2\%
& 65.3
& 1767
& 85.1
& 66.9
& 96.5\%
& 2.099 \\
\hline

\textbf{Ours}
& \textbf{64.2}
& \textbf{79.5}
& \textbf{61.0}
& \textbf{54.7}
& \textbf{97.9\%}
& \textbf{67.0}
& \textbf{1831}
& \textbf{88.0}
& \textbf{70.9}
& \textbf{100.3\%}
& 2.099 \\

\bottomrule
\end{tabular*}

\caption{
\textbf{Performance comparisons on LLaVA-NeXT-7B with an
average visual-token budget of 320.}}
\label{tab:llava_next}
\vspace{-2mm}
\end{table*}

\begin{table*}[bht!]
\centering
\small
\setlength{\tabcolsep}{3.0pt}
\renewcommand{\arraystretch}{1.20}

\begin{tabular*}{\textwidth}{@{\extracolsep{\fill}}lcccccccccccc@{}}
\Xhline{1pt}
\multirow{2}{*}{\textbf{Method}}
& \multicolumn{5}{c}{\textbf{General Visual Understanding}}
& \multicolumn{6}{c}{\textbf{Comprehensive Reasoning \& Robustness}}
& \multirow{2}{*}{\makecell{\textbf{Theor.}\\\textbf{FLOPs (T)}}} \\
\cmidrule(lr){2-6}
\cmidrule(lr){7-12}

& \textbf{RWQA}
& \textbf{VQA}$^{\text{Text}}$
& \textbf{AI2D}
& \textbf{VSR}
& \textbf{Avg.}
& \textbf{MMB}
& \textbf{MME}
& \textbf{POPE}
& \textbf{HallB}
& \textbf{SQA}$^{\text{IMG}}$
& \textbf{Avg.}
& \\
\Xhline{1pt}

\rowcolor{lightgray}
\multicolumn{13}{c}{\textit{Upper Bound, 1,296 Visual Tokens (100\%)}} \\

Vanilla$^\dagger$
& 70.4
& 81.3
& 83.1
& 83.3
& 100\%
& 84.7
& 2339.4
& 88.8
& 61.2
& 95.4
& 100\%
& 10.671 \\
\hline

\rowcolor{lightgray}
\multicolumn{13}{c}{\textit{Retain 777 Visual Tokens on Average (60\%)}} \\

FastV$^\dagger$
& 65.8
& 79.8
& 78.9
& 82.8
& 96.5\%
& 83.1
& 2247.3
& 88.3
& 59.8
& 90.5
& 97.2\%
& 6.279 \\
\hline

PyramidDrop$^\dagger$
& 66.8
& 78.5
& 78.5
& 82.9
& 96.4\%
& 82.3
& 2264.3
& 88.4
& 58.9
& 88.8
& 96.6\%
& 6.279 \\
\hline

VisionZip$^\dagger$
& 67.3
& \textbf{80.1}
& 79.4
& 82.7
& 97.2\%
& 83.6
& 2328.4
& 88.4
& 60.7
& 90.7
& 98.4\%
& 6.279 \\
\hline

VScan$^\dagger$
& \textbf{69.8}
& 79.1
& 81.4
& 83.4
& 98.6\%
& \textbf{84.4}
& 2249.8
& \textbf{89.4}
& 62.7
& 91.2
& 98.9\%
& 6.279 \\
\hline

\multirow{2}{*}{\textbf{Ours}}
& 68.9
& 80.0
& \textbf{84.3}
& \textbf{84.6}
&
& 84.3
& \textbf{2394.3}
& 89.2
& \textbf{63.5}
& \textbf{94.8}
&
& \multirow{2}{*}{6.279} \\

& \textcolor[HTML]{00B894}{\textbf{97.9\%}}
& \textcolor[HTML]{00B894}{\textbf{98.4\%}}
& \textcolor[HTML]{00B894}{\textbf{101.4\%}}
& \textcolor[HTML]{00B894}{\textbf{101.6\%}}
& \textcolor[HTML]{00B894}{\textbf{99.8\%}}
& \textcolor[HTML]{00B894}{\textbf{99.5\%}}
& \textcolor[HTML]{00B894}{\textbf{102.3\%}}
& \textcolor[HTML]{00B894}{\textbf{100.5\%}}
& \textcolor[HTML]{00B894}{\textbf{103.8\%}}
& \textcolor[HTML]{00B894}{\textbf{99.4\%}}
& \textcolor[HTML]{00B894}{\textbf{101.1\%}}
& \\
\hline

\rowcolor{lightgray}
\multicolumn{13}{c}{\textit{Retain 518 Visual Tokens on Average (40\%)}} \\

FastV$^\dagger$
& 64.7
& 75.8
& 76.4
& 82.2
& 93.9\%
& 82.1
& 2141.8
& 84.8
& 58.3
& 88.5
& 94.4\%
& 4.146 \\
\hline

PyramidDrop$^\dagger$
& 65.1
& 77.8
& 75.7
& 81.4
& 94.2\%
& 82.3
& 2196.2
& 87.4
& 57.8
& 86.1
& 94.8\%
& 4.146 \\
\hline

VisionZip$^\dagger$
& 67.4
& 76.6
& 75.5
& 82.3
& 94.9\%
& 82.8
& 2221.4
& 88.2
& 58.4
& 88.7
& 96.1\%
& 4.146 \\
\hline

VScan$^\dagger$
& 67.9
& 78.7
& 78.4
& 82.6
& 96.7\%
& \textbf{83.4}
& 2261.1
& 88.3
& 61.4
& 89.3
& 97.7\%
& 4.146 \\
\hline

\multirow{2}{*}{\textbf{Ours}}
& \textbf{69.2}
& \textbf{79.3}
& \textbf{82.3}
& \textbf{84.0}
&
& 83.0
& \textbf{2372.4}
& \textbf{88.8}
& \textbf{62.5}
& \textbf{93.2}
&
& \multirow{2}{*}{4.146} \\

& \textcolor[HTML]{00B894}{\textbf{98.3\%}}
& \textcolor[HTML]{00B894}{\textbf{97.5\%}}
& \textcolor[HTML]{00B894}{\textbf{99.0\%}}
& \textcolor[HTML]{00B894}{\textbf{100.8\%}}
& \textcolor[HTML]{00B894}{\textbf{98.9\%}}
& \textcolor[HTML]{00B894}{\textbf{98.0\%}}
& \textcolor[HTML]{00B894}{\textbf{101.4\%}}
& \textcolor[HTML]{00B894}{\textbf{100.0\%}}
& \textcolor[HTML]{00B894}{\textbf{102.1\%}}
& \textcolor[HTML]{00B894}{\textbf{97.7\%}}
& \textcolor[HTML]{00B894}{\textbf{99.8\%}}
& \\
\hline

\rowcolor{lightgray}
\multicolumn{13}{c}{\textit{Retain 259 Visual Tokens on Average (20\%)}} \\

FastV$^\dagger$
& 55.5
& 67.4
& 69.8
& 77.4
& 84.7\%
& 78.2
& 1861.1
& 78.6
& 53.7
& 82.3
& 86.9\%
& 2.053 \\
\hline

PyramidDrop$^\dagger$
& 60.3
& 68.2
& 71.2
& 76.9
& 86.9\%
& 78.1
& 1984.6
& 85.1
& 54.5
& 82.4
& 89.7\%
& 2.053 \\
\hline

VisionZip$^\dagger$
& 61.2
& 70.2
& 71.4
& 80.7
& 89.0\%
& \textbf{81.3}
& 2047.3
& 87.5
& 54.1
& 84.0
& 91.7\%
& 2.053 \\
\hline

VScan$^\dagger$
& 64.8
& 75.6
& 72.8
& 79.1
& 91.9\%
& 79.6
& 2117.7
& 86.1
& 57.4
& 86.9
& 93.3\%
& 2.053 \\
\hline

\multirow{2}{*}{\textbf{Ours}}
& \textbf{66.0}
& \textbf{76.4}
& \textbf{76.2}
& \textbf{81.8}
&
& 81.0
& \textbf{2226.8}
& \textbf{88.0}
& \textbf{59.1}
& \textbf{89.0}
&
& \multirow{2}{*}{2.053} \\

& \textcolor[HTML]{00B894}{\textbf{93.8\%}}
& \textcolor[HTML]{00B894}{\textbf{94.0\%}}
& \textcolor[HTML]{00B894}{\textbf{91.7\%}}
& \textcolor[HTML]{00B894}{\textbf{98.2\%}}
& \textcolor[HTML]{00B894}{\textbf{94.4\%}}
& \textcolor[HTML]{00B894}{\textbf{95.6\%}}
& \textcolor[HTML]{00B894}{\textbf{95.2\%}}
& \textcolor[HTML]{00B894}{\textbf{99.1\%}}
& \textcolor[HTML]{00B894}{\textbf{96.6\%}}
& \textcolor[HTML]{00B894}{\textbf{93.3\%}}
& \textcolor[HTML]{00B894}{\textbf{96.0\%}}
& \\

\bottomrule
\end{tabular*}

\caption{\textbf{Performance comparisons on Qwen3-VL-8B under different visual-token budgets.} $^\dagger$ denotes results reproduced using official code.}
\label{tab:qwen3_vl_8b}
\vspace{-3mm}
\end{table*}

\section{Experiments}
\subsection{Experimental Setup}
\subsubsection{Models.} We evaluate PLD-Prune on three representative open-source VLMs: LLaVA-1.5-7B~\cite{liu2023improvedllava}, LLaVA-NeXT-7B~\cite{liu2024llavanext}, and Qwen3-VL-8B~\cite{Qwen3-VL}, keeping all pretrained parameters frozen.

\begin{figure*}[h]
\centering
\includegraphics[width=\textwidth]{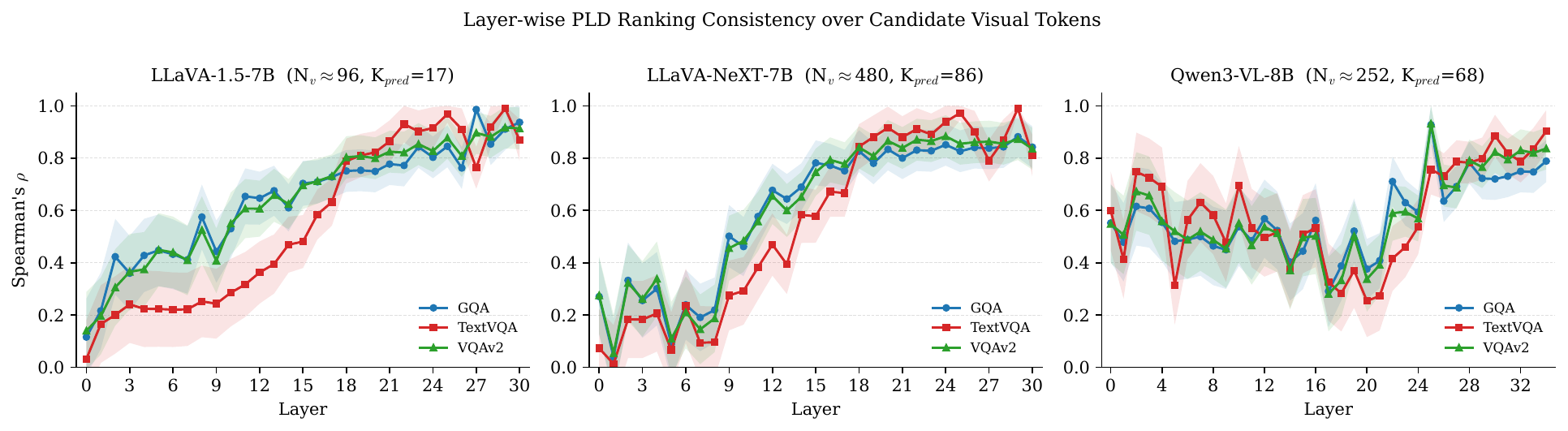}
\caption{ \textbf{Layer-wise consistency of PLD rankings.} We compute Spearman's rank correlation between the PLD ranking at each decoder layer and that at the final layer over the same $N_v$ candidate visual tokens, and average the correlations across samples for each benchmark. At the selected pruning layer, the top-$K_{\mathrm{pred}}$ tokens are retained during inference.}
\label{fig:qa_generalize}
\end{figure*}

\noindent\textbf{Benchmarks.} We group the evaluation benchmarks into two categories. \emph{General Visual Understanding} includes GQA~\cite{hudson2019gqa}, VQAv2~\cite{goyal2017vqa}, TextVQA~\cite{singh2019towards}, VizWiz~\cite{gurari2018vizwiz}, SEED-Bench~\cite{li2023seed}, RealWorldQA~\cite{xai2024realworldqa}, AI2D~\cite{kembhavi2016diagram}, and VSR~\cite{Liu2022VisualSR}; \emph{Comprehensive Reasoning and Robustness} includes MMBench~\cite{liu2024mmbench}, MME~\cite{fu2023mme}, POPE~\cite{Lihallucination2023}, HallusionBench~\cite{guan2024hallusionbench}, and ScienceQA-IMG~\cite{lu2022learn}.

\noindent\textbf{Baselines.}
We compare PLD-Prune against five representative training-free pruning methods: FastV~\cite{chen2024image}, SparseVLM~\cite{zhang2024sparsevlm}, VisionZip~\cite{yang2025visionzip}, PyramidDrop~\cite{xing2025pyramiddrop}, and VScan~\cite{zhang2025vscan}. We report official metrics following official protocols, with token count and prefill FLOPs for efficiency analysis. See supplementary material for details.

\subsection{Main Results}
\subsubsection{Results on LLaVA Models.} We first evaluate PLD-Prune on LLaVA-1.5-7B under different visual-token budgets, as shown in Table~\ref{tab:llava}. With 192, 128, and 64 retained tokens on average, PLD-Prune achieves performance retention rates of 100.1\%, 99.6\%, and 98.7\% on general visual understanding, and 99.2\%, 98.9\%, and 98.1\% on comprehensive reasoning and robustness, outperforming all baselines at all three budgets. Notably, with only 64 retained tokens, it outperforms VScan by 1.7 points on comprehensive reasoning and robustness, suggesting that answer-aware selection better preserves key visual evidence under aggressive compression.

As shown in Table~\ref{tab:llava_next}, with 320 retained tokens on average, PLD-Prune achieves retention rates of 97.9\% and 100.3\% for the two benchmark groups on LLaVA-NeXT-7B, outperforming VScan by 3.7 and 3.8 percentage points, respectively.

\subsubsection{Results on Qwen3-VL.}
We further evaluate PLD-Prune on Qwen3-VL-8B, a native multimodal architecture. As shown in Table~\ref{tab:qwen3_vl_8b}, it achieves the best average performance across visual token budgets. With 60\% of the visual tokens retained, it reaches 99.8\% and 101.1\% of the Vanilla performance on the two benchmark categories, respectively, remaining comparable to the Vanilla model overall. Even with only 20\% of the visual tokens retained, it still maintains retention rates of 94.4\% and 96.0\% on the two categories, respectively. This result further shows that PLD-Prune remains effective on the Qwen3-VL architecture.

\subsubsection{Efficiency Study.}
We further compare the inference efficiency of PLD-Prune across VLM backbones in Table~\ref{tab:efficiency}. All reported latencies include the overhead of visual-token selection. Compared with the Vanilla model, PLD-Prune achieves end-to-end speedups of 1.31$\times$, 1.37$\times$, and 1.31$\times$ on LLaVA-1.5-7B, LLaVA-NeXT-7B, and Qwen3-VL-8B, respectively. It also obtains prefill speedups of 1.25$\times$, 1.38$\times$, and 1.30$\times$, with LLaVA-NeXT-7B benefiting the most due to its longer visual sequence. Meanwhile, KV cache usage drops to 19.7\%, 15.6\%, and 22.1\% of the Vanilla baseline, and peak GPU memory decreases from 16.42, 18.46, and 25.49 GB to 14.75, 15.83, and 19.97 GB. Notably, the reduction in visual-token FLOPs does not translate proportionally into wall-clock speedup, as practical inference also involves visual encoding and autoregressive decoding.

\begin{table}[bht!]
\centering
\small
\setlength{\tabcolsep}{1.5pt}
\renewcommand{\arraystretch}{1.18}

\begin{tabular*}{\columnwidth}{
@{\extracolsep{\fill}}lcccc@{}}
\Xhline{1pt}

\textbf{Method}
& \textbf{FLOPs} $\downarrow$
& \makecell{\textbf{Latency} $\downarrow$\\
            \scriptsize Total / Prefill}
& \makecell{\textbf{KV}\\\textbf{Cache} $\downarrow$}
& \makecell{\textbf{Mem.}\\\textbf{(GB)} $\downarrow$} \\

\Xhline{1pt}

\rowcolor{lightgray}
\multicolumn{5}{c}{\textit{LLaVA-1.5-7B}} \\

Vanilla
& 3.817 T
& \makecell{
    136 \,(1.00$\times$)\\
    104 \,(1.00$\times$)}
& \makecell{
    100.0\%\\
    (318.0)}
& 16.42 \\

VScan$^{\dagger}$ (11.1\%)
& \textcolor[HTML]{0984E3}{\textbf{0.415 T}}
& \makecell{
    114 \,(1.19$\times$)\\
    94 \,(1.11$\times$)}
& \makecell{
    21.6\%\\
    (68.7)}
& 15.12 \\

\textbf{Ours} \textbf{(11.1\%)}
& \textcolor[HTML]{0984E3}{\textbf{0.415 T}}
& \makecell{
    \textcolor[HTML]{0984E3}{\textbf{104 \,(1.31$\times$)}}\\
    \textcolor[HTML]{0984E3}{\textbf{83 \,(1.25$\times$)}}}
& \makecell{
    \textcolor[HTML]{0984E3}{\textbf{19.7\%}}\\
    \textcolor[HTML]{0984E3}{\textbf{(62.8)}}}
& \textcolor[HTML]{0984E3}{\textbf{14.75}} \\

\hline

\rowcolor{lightgray}
\multicolumn{5}{c}{\textit{LLaVA-NeXT-7B}} \\

Vanilla
& 20.825 T
& \makecell{
    337 \,(1.00$\times$)\\
    301 \,(1.00$\times$)}
& \makecell{
    100.0\%\\
    (1156.0)}
& 18.46 \\

VScan$^{\dagger}$ (11.1\%)
& \textcolor[HTML]{0984E3}{\textbf{2.099 T}}
& \makecell{
    278 \,(1.21$\times$)\\
    248 \,(1.21$\times$)}
& \makecell{
    17.2\%\\
    (198.8)}
& 16.34 \\

\textbf{Ours} \textbf{(11.1\%)}
& \textcolor[HTML]{0984E3}{\textbf{2.099 T}}
& \makecell{
    \textcolor[HTML]{0984E3}{\textbf{246 \,(1.37$\times$)}}\\
    \textcolor[HTML]{0984E3}{\textbf{218 \,(1.38$\times$)}}}
& \makecell{
    \textcolor[HTML]{0984E3}{\textbf{15.6\%}}\\
    \textcolor[HTML]{0984E3}{\textbf{(180.3)}}}
& \textcolor[HTML]{0984E3}{\textbf{15.83}} \\

\hline

\rowcolor{lightgray}
\multicolumn{5}{c}{\textit{Qwen3-VL-8B}} \\

Vanilla
& 10.671 T
& \makecell{
    318 \,(1.00$\times$)\\
    242 \,(1.00$\times$)}
& \makecell{
    100.0\%\\
    (192.2)}
& 25.49 \\

VScan$^{\dagger}$ (20.0\%)
& \textcolor[HTML]{0984E3}{\textbf{2.053 T}}
& \makecell{
    267 \,(1.19$\times$)\\
    207 \,(1.17$\times$)}
& \makecell{
    24.0\%\\
    (46.1)}
& 20.55 \\

\textbf{Ours} \textbf{(20.0\%)}
& \textcolor[HTML]{0984E3}{\textbf{2.053 T}}
& \makecell{
    \textcolor[HTML]{0984E3}{\textbf{242 \,(1.31$\times$)}}\\
    \textcolor[HTML]{0984E3}{\textbf{186 \,(1.30$\times$)}}}
& \makecell{
    \textcolor[HTML]{0984E3}{\textbf{22.1\%}}\\
    \textcolor[HTML]{0984E3}{\textbf{(42.4)}}}
& \textcolor[HTML]{0984E3}{\textbf{19.97}} \\

\bottomrule
\end{tabular*}

\caption{\textbf{Practical efficiency comparison on POPE across different VLM backbones.} Average per-sample total and prefill latencies are reported in milliseconds, average KV cache usage in MB, and peak GPU memory in GB. $^\dagger$ denotes results reproduced using official code.}
\label{tab:efficiency}
\vspace{-3mm}
\end{table}

\subsection{Ranking Stability on Open-Ended VQA Tasks}
We compare intermediate-layer PLD rankings with the final-layer ranking on GQA, TextVQA, and VQAv2 using Spearman's rank correlation over the same $N_v$ candidate visual tokens, averaged across samples. During pruning, the Top-$K_{\mathrm{pred}}$ tokens at the selected layer are retained for subsequent decoder layers.

As shown in Fig.~\ref{fig:qa_generalize}, correlations increase with decoder depth, typically exceeding $0.8$ in the middle-to-late layers for LLaVA-1.5-7B and LLaVA-NeXT-7B. Qwen3-VL-8B exhibits larger fluctuations in middle layers, potentially due to its DeepStack fusion of multi-layer visual features~\cite{Qwen3-VL}, but becomes more consistent with the final-layer ranking at greater depths. These results support prediction-conditioned pruning in the middle-to-late layers.

\begin{table}[bht!]
\centering
\small
\setlength{\tabcolsep}{3.0pt}
\renewcommand{\arraystretch}{1.20}
\begin{minipage}{0.98\columnwidth}
\footnotesize
\textit{Note:} SRA, DEC, and PLD denote Salient Region
Anchoring, Diverse Evidence Complementation, and
Pseudo-label Logit Decomposition, respectively.
\end{minipage}

\begin{tabular*}{\columnwidth}{@{\extracolsep{\fill}}lccccc@{}}
\Xhline{1pt}

\multirow{2}{*}{\textbf{Variant}}
& \multicolumn{2}{c}{\textbf{VE Selection}}
& \multicolumn{1}{c}{\textbf{LLM}}
& \multicolumn{2}{c}{\textbf{Performance}} \\
\cmidrule(lr){2-3}
\cmidrule(lr){4-4}
\cmidrule(lr){5-6}

& \textbf{SRA}
& \textbf{DEC}
& \textbf{Scoring}
& \textbf{MME}
& \textbf{POPE} \\

\Xhline{1pt}

\textbf{Ours}
& \checkmark
& \checkmark
& PLD
& \textbf{1752}
& \textbf{86.4} \\

w/o SRA
& -
& \checkmark
& PLD
& 1714\textsubscript{\textcolor[HTML]{D63031}{\textbf{-38}}}
& 82.7\textsubscript{\textcolor[HTML]{D63031}{\textbf{-3.7}}} \\

w/o DEC
& \checkmark
& -
& PLD
& 1728\textsubscript{\textcolor[HTML]{D63031}{\textbf{-24}}}
& 84.1\textsubscript{\textcolor[HTML]{D63031}{\textbf{-2.3}}} \\

w/o PLD~(VE-only)
& \checkmark
& \checkmark
& -
& 1668\textsubscript{\textcolor[HTML]{D63031}{\textbf{-84}}}
& 82.9\textsubscript{\textcolor[HTML]{D63031}{\textbf{-3.5}}} \\
\hline

Feature Norm
& \checkmark
& \checkmark
& Norm
& 1687\textsubscript{\textcolor[HTML]{D63031}{\textbf{-65}}}
& 83.5\textsubscript{\textcolor[HTML]{D63031}{\textbf{-2.9}}} \\

V-T Similarity
& \checkmark
& \checkmark
& V-T
& 1706\textsubscript{\textcolor[HTML]{D63031}{\textbf{-46}}}
& 81.5\textsubscript{\textcolor[HTML]{D63031}{\textbf{-4.9}}} \\

T-V Attention
& \checkmark
& \checkmark
& T-V
& 1703\textsubscript{\textcolor[HTML]{D63031}{\textbf{-49}}}
& 82.3\textsubscript{\textcolor[HTML]{D63031}{\textbf{-4.1}}} \\

\bottomrule
\end{tabular*}

\caption{\textbf{Ablation study on different components and scoring strategies.}
Results are reported on MME and POPE with LLaVA-1.5-7B
at 11.1\% average visual-token retention.}
\label{tab:ablation}
\vspace{-2mm}
\end{table}

\subsection{Ablation Study}
As shown in Table~\ref{tab:ablation}, we ablate the proposed components and alternative scoring strategies on LLaVA-1.5-7B. Removing SRA reduces MME and POPE by 38 and 3.7 points, respectively, indicating its role in preserving spatial coverage and improving hallucination robustness. Removing DEC causes drops of 24 and 2.3 points, highlighting the importance of diverse evidence complementation in mitigating local information loss. Removing PLD leads to the largest drops (84 points on MME and 3.5 points on POPE), confirming its importance for identifying task-relevant visual evidence.

\section{Conclusion}
We revisit visual token pruning in VLMs through prediction-logit decomposition rather than visual saliency or text-to-vision attention. We propose a training-free method that combines spatially aware candidate selection with pseudo-label logit decomposition to identify visual tokens with the strongest source-routed support for the intermediate pseudo-label logit. Experiments on LLaVA-1.5-7B, LLaVA-NeXT-7B, and Qwen3-VL-8B show higher average performance than existing training-free baselines, near-lossless performance under aggressive compression, and substantial reductions in FLOPs, latency, and memory.

\section*{Acknowledgments}
This work was supported by the National Key Research and Development Program of China under Grant 2024YFC3308500, Beijing Municipal Natural Science Foundation under Grant L251042, National Natural Science Foundation of China under Grant 62406036, CCF-Taobao \& Tmall Group TECH Kangaroo Fund (No. CCF-Taobao \& Tmall Group 2026003), Key Laboratory of Knowledge Mining and Services for Integrated Publishing in Education under Grant KT20250804, and the State Key Laboratory of Networking and Switching Technology under Grant NST20250110.

\bibliography{aaai2027}
\clearpage
\appendix

\section{Complexity Analysis}
To provide a standardized reference under matched
visual-token budgets, we report budget-normalized theoretical
prefill FLOPs for visual-token processing in the LLM decoder,
following the convention adopted by prior visual-token
pruning methods such as PyramidDrop~\cite{xing2025pyramiddrop} and VScan~\cite{zhang2025vscan}. Given an average retained visual-token budget $N$, we assume that $N$ visual tokens are processed uniformly across all decoder layers:
\begin{equation}
\mathrm{FLOPs}
=
L\left(
4Nd^2 + 3Ndd_{\mathrm{ff}} + 2N^2d
\right),
\end{equation}
where $L$ is the number of decoder layers, $d$ is the hidden
size, and $d_{\mathrm{ff}}$ is the FFN intermediate dimension.
This estimate depends only on the average retained-token
budget and is intended as a budget-normalized complexity
proxy rather than a method-specific runtime estimate.
Methods with the same average budget therefore share the
same reported value, although their actual computation may
differ because of layer-wise token schedules and selection
overheads. We evaluate practical efficiency separately using
measured end-to-end and prefill latencies, KV cache usage,
and peak GPU memory, where the reported latencies include
the complete visual-token selection overhead.

\section{Implementation Details}
For each evaluated VLM, we follow the official inference
configuration. For shallow VE selection, we use layer
$\ell_x=6$ for LLaVA-1.5 and LLaVA-NeXT and $\ell_x=9$
for Qwen3-VL, corresponding to zero-indexed layers 5 and 8,
respectively. The penultimate VE layer provides deep semantic
features. For Qwen models without a \texttt{[CLS]} token,
visual-token saliency is computed from the average attention
received from other visual tokens. The VE-side budget satisfies
$K=K_1+K_2$, which PLD further reduces to
$K_{\mathrm{pred}}$. PLD is applied at decoder layer 19 for
LLaVA-1.5 and LLaVA-NeXT and layer 27 for Qwen3-VL. With the total VE-side budget fixed, we evaluate three
SRA-to-DEC allocation ratios: $1:3$, $1:1$, and $3:1$,
yielding 100.4\%, 101.1\%, and 99.8\% normalized
performance, respectively. The balanced allocation
performs best, suggesting a favorable trade-off between
spatial anchoring and feature diversity. We therefore
adopt $K_1=K_2=K/2$ by default.

PLD runs within the same prefill pass. Up to the selected
decoder layer, we retain the source-wise attention updates from
the last text position to the candidate visual tokens. Once the
pseudo-label is obtained, these updates are projected onto its
logit direction without recomputing preceding decoder layers.
All experiments are conducted on NVIDIA A800-SXM4-40GB GPUs
with the same attention backend and inference settings. The
reported latency and peak memory include the complete VE-side
selection, PLD computation, and token-ranking overhead.

\begin{table*}[t]
\centering
\small
\setlength{\tabcolsep}{4.5pt}
\renewcommand{\arraystretch}{1.25}

\begin{minipage}{0.98\textwidth}
\footnotesize
\textit{Note:} The layer-averaged visual-token budget is computed as
$\bar{K}=[\ell K+(L-\ell)K_{\mathrm{pred}}]/L$, where $L$
is the number of decoder layers. For dynamic-resolution
backbones, the number of spatial regions varies with the
visual-token grid.
\end{minipage}
\vspace{2pt}

\begin{tabular*}{\textwidth}{
@{\extracolsep{\fill}}lccccccc@{}}
\Xhline{1pt}

\multirow{2}{*}{\textbf{Backbone}}
& \makecell{\textbf{Layer-Averaged}\\\textbf{Budget}}
& \makecell{\textbf{Spatial}\\\textbf{Partition}}
& \makecell{\textbf{Shallow VE}\\$\boldsymbol{\ell_x}$}
& \makecell{\textbf{Deep VE}\\$\boldsymbol{\ell_y}$}
& \makecell{\textbf{Candidate}\\$\boldsymbol{K}$}
& \makecell{\textbf{PLD Layer}\\$\boldsymbol{\ell}$}
& \makecell{\textbf{Retained}\\$\boldsymbol{K_{\mathrm{pred}}}$}
\\[-1mm]

&
&
&
&
&
&
&
\\[-3mm]

\Xhline{1pt}

\multirow{3}{*}{LLaVA-1.5-7B}
& 192
& \multirow{3}{*}{\makecell{$4\times4$ regions\\($6\times6$ patches)}}
& 6
& Penult.
& 288
& 19
& 52
\\
\cline{2-2}\cline{4-8}

& 128
&
& 6
& Penult.
& 192
& 19
& 34
\\
\cline{2-2}\cline{4-8}

& 64
&
& 6
& Penult.
& 96
& 19
& 17
\\
\hline

LLaVA-NeXT-7B
& 320
& \makecell{$4\times4$ regions\\($6\times6$ patches)}
& 6
& Penult.
& 480
& 19
& 86
\\
\hline

\multirow{3}{*}{Qwen3-VL-8B}
& 60\%
& \multirow{3}{*}{\makecell{Dynamic\\($4\times4$ windows)}}
& 9
& Penult.
& $0.734N$
& 27
& $0.271K$
\\
\cline{2-2}\cline{4-8}

& 40\%
&
& 9
& Penult.
& $0.489N$
& 27
& $0.271K$
\\
\cline{2-2}\cline{4-8}

& 20\%
&
& 9
& Penult.
& $0.245N$
& 27
& $0.271K$
\\
\hline

\multirow{3}{*}{InternVL3.5-8B}
& 60\%
& \multirow{3}{*}{\makecell{Dynamic\\($4\times4$ windows)}}
& 9
& Penult.
& $0.734N$
& 27
& $0.271K$
\\
\cline{2-2}\cline{4-8}

& 40\%
&
& 9
& Penult.
& $0.489N$
& 27
& $0.271K$
\\
\cline{2-2}\cline{4-8}

& 20\%
&
& 9
& Penult.
& $0.245N$
& 27
& $0.271K$
\\

\bottomrule
\end{tabular*}

\caption{\textbf{Implementation configurations for VE-side candidate construction and PLD pruning.}
All layer indices are one-indexed. The VE-side budget is evenly split between SRA and DEC, with $K_1=K_2=K/2$. The penultimate VE layer is used to obtain deep semantic features. For dynamic-resolution backbones, $N$ denotes the input-dependent number of visual tokens.}
\label{supp:tab:implementation_config}
\vspace{-3mm}
\end{table*}

\begin{table*}[h]
\centering
\small
\setlength{\tabcolsep}{4.5pt}
\renewcommand{\arraystretch}{1.25}

\begin{minipage}{0.98\textwidth}
\footnotesize
\textit{Note:} All GPT-based scores are evaluated using the fixed snapshot
\texttt{gpt-4o-mini-2024-07-18} under the same evaluation protocol.
Differences from previously reported scores can arise from changes in the
GPT evaluator version.
\end{minipage}
\vspace{2mm}

\begin{tabular*}{\textwidth}{
@{\extracolsep{\fill}}lcccccccc@{}}
\Xhline{1pt}

\multirow{2}{*}{\textbf{Method}}
& \multicolumn{2}{c}{\textbf{TGIF}}
& \multicolumn{2}{c}{\textbf{MSVD}}
& \multicolumn{2}{c}{\textbf{MSRVTT}}
& \multicolumn{2}{c}{\textbf{ActivityNet}} \\
\cmidrule(lr){2-3}
\cmidrule(lr){4-5}
\cmidrule(lr){6-7}
\cmidrule(lr){8-9}

& \textbf{Acc.}
& \textbf{Score}
& \textbf{Acc.}
& \textbf{Score}
& \textbf{Acc.}
& \textbf{Score}
& \textbf{Acc.}
& \textbf{Score} \\
\Xhline{1pt}

\rowcolor{lightgray}
\multicolumn{9}{c}{
\textit{Upper Bound, Full Video Tokens (100\%)}} \\

Video-LLaVA-7B~
& 43.3
& 2.85
& 58.0
& 3.42
& 41.2
& 2.79
& 38.3
& 2.44 \\
\hline

\rowcolor{lightgray}
\multicolumn{9}{c}{
\textit{Training-Free Token Pruning Methods}} \\

FastV$^\dagger$
& 41.0
& 1.29
& 54.3
& 3.11
& 38.6
& 1.68
& 36.1
& 1.85 \\
\hline

PyramidDrop$^\dagger$
& 42.3
& 2.36
& 55.5
& 3.21
& 39.1
& 1.75
& 37.4
& 1.93 \\
\hline

VisionZip$^\dagger$
& 42.8
& 2.39
& 55.2
& 3.28
& 40.4
& 2.12
& 39.0
& 2.44 \\
\hline

VScan$^\dagger$
& 42.5
& \textbf{3.35}
& 55.6
& 3.32
& 41.1
& 2.48
& \textbf{39.3}
& \textbf{2.48} \\
\hline

\textbf{Ours}
& \textbf{43.7}
& 2.86
& \textbf{57.9}
& \textbf{3.44}
& \textbf{42.1}
& \textbf{2.82}
& 39.1
& 2.46 \\

\bottomrule
\end{tabular*}

\caption{
\textbf{Performance comparisons on Video-LLaVA-7B across four video
understanding tasks.}
The best results among training-free pruning methods are shown in bold.
$^\dagger$ denotes results based on our re-implementation.
}
\label{supp:tab:video_llava}
\vspace{-3mm}
\end{table*}

\section{Supplementary Experiments and Discussion}

\begin{table*}[bht!]
\centering
\small
\setlength{\tabcolsep}{3.0pt}
\renewcommand{\arraystretch}{1.20}

\begin{tabular*}{\textwidth}{@{\extracolsep{\fill}}lcccccccccccc@{}}
\Xhline{1pt}
\multirow{2}{*}{\textbf{Method}}
& \multicolumn{5}{c}{\textbf{General Visual Understanding }}
& \multicolumn{6}{c}{\textbf{Comprehensive Reasoning \& Robustness}}
& \multirow{2}{*}{\makecell{\textbf{Theor.}\\\textbf{FLOPs (T)}}} \\
\cmidrule(lr){2-6}
\cmidrule(lr){7-12}

& \textbf{RWQA}
& \textbf{VQA}$^{\text{Text}}$
& \textbf{AI2D}
& \textbf{VSR}
& \textbf{Avg.}
& \textbf{MMB}
& \textbf{MME}
& \textbf{POPE}
& \textbf{HallB}
& \textbf{SQA}$^{\text{IMG}}$
& \textbf{Avg.}
& \\
\Xhline{1pt}

\rowcolor{lightgray}
\multicolumn{13}{c}{\textit{Upper Bound, 100\% Visual Tokens}} \\

Vanilla
& 67.0
& 84.0
& 82.5
& 81.4
& 100.0\%
& 82.2
& 2268.4
& 87.6
& 53.2
& 89.4
& 100.0\%
& 9.593 \\
\hline

\rowcolor{lightgray}
\multicolumn{13}{c}{\textit{Retain 60\% Visual Tokens}} \\

FastV$^\dagger$
& 63.1
& 73.0
& 77.9
& 80.5
& 93.6\%
& 80.2
& 2168.5
& 86.3
& 52.9
& 83.8
& 97.0\%
& 5.670 \\
\hline

PyramidDrop$^\dagger$
& 64.1
& 76.1
& 78.1
& 80.9
& 95.1\%
& 81.2
& 2162.7
& 87.0
& 52.8
& 84.2
& 97.4\%
& 5.670 \\
\hline

VisionZip$^\dagger$
& 64.5
& 78.3
& 79.0
& 79.4
& 95.7\%
& 81.5
& 2219.6
& 87.4
& 53.0
& 84.8
& 98.2\%
& 5.670 \\
\hline

VScan$^\dagger$
& 62.8
& 77.6
& 79.6
& 81.0
& 95.5\%
& 81.0
& 2238.1
& 86.6
& 54.4
& 86.5
& 99.0\%
& 5.670 \\
\hline

\textbf{Ours}
& \textbf{68.2}
& \textbf{78.6}
& \textbf{81.6}
& \textbf{88.7}
& \textbf{100.8\%}
& \textbf{81.6}
& \textbf{2314.7}
& \textbf{88.8}
& \textbf{57.1}
& \textbf{87.5}
& \textbf{101.6\%}
& 5.670 \\
\hline

\rowcolor{lightgray}
\multicolumn{13}{c}{\textit{Retain 40\% Visual Tokens}} \\

FastV$^\dagger$
& 61.8
& 72.4
& 75.4
& 79.8
& 92.0\%
& 79.4
& 2040.8
& 85.0
& 51.0
& 81.6
& 94.1\%
& 3.753 \\
\hline

PyramidDrop$^\dagger$
& 63.0
& 73.8
& 76.3
& 80.0
& 93.2\%
& 80.1
& 2128.3
& 86.6
& 51.8
& 82.9
& 96.0\%
& 3.753 \\
\hline

VisionZip$^\dagger$
& 63.6
& \textbf{77.2}
& 77.1
& 79.0
& 94.3\%
& 80.4
& 2142.6
& 87.2
& 52.1
& 83.1
& 96.5\%
& 3.753 \\
\hline

VScan$^\dagger$
& 61.3
& 76.9
& 76.6
& 80.9
& 93.8\%
& 80.7
& 2194.9
& 84.7
& 53.1
& 84.5
& 97.2\%
& 3.753 \\
\hline

\textbf{Ours}
& \textbf{69.1}
& 76.8
& \textbf{81.0}
& \textbf{88.2}
& \textbf{100.3\%}
& \textbf{80.9}
& \textbf{2331.8}
& \textbf{88.5}
& \textbf{56.0}
& \textbf{87.3}
& \textbf{101.0\%}
& 3.753 \\
\hline

\rowcolor{lightgray}
\multicolumn{13}{c}{\textit{Retain 20\% Visual Tokens}} \\

FastV$^\dagger$
& 55.5
& 68.7
& 69.3
& 75.0
& 85.2\%
& 76.5
& 1849.6
& 78.0
& 47.4
& 77.2
& 87.8\%
& 1.863 \\
\hline

PyramidDrop$^\dagger$
& 60.0
& 70.3
& 72.4
& 77.6
& 89.1\%
& 77.3
& 2018.5
& 84.2
& 48.7
& 79.1
& 91.8\%
& 1.863 \\
\hline

VisionZip$^\dagger$
& 61.1
& 74.0
& 71.3
& 78.1
& 90.4\%
& 78.2
& 1935.4
& 85.3
& 48.9
& 79.9
& 91.8\%
& 1.863 \\
\hline

VScan$^\dagger$
& 57.1
& 74.3
& 71.0
& 78.6
& 89.1\%
& \textbf{80.8}
& 2024.7
& 82.5
& 49.6
& 82.7
& 93.5\%
& 1.863 \\
\hline

\textbf{Ours}
& \textbf{67.4}
& \textbf{75.7}
& \textbf{78.7}
& \textbf{86.4}
& \textbf{98.1\%}
& 80.4
& \textbf{2297.2}
& \textbf{87.1}
& \textbf{52.7}
& \textbf{86.6}
& \textbf{98.9\%}
& 1.863 \\

\bottomrule
\end{tabular*}

\caption{
\textbf{Performance comparisons on Qwen2.5-VL-7B under
different visual-token budgets.}
$^\dagger$ denotes results reproduced using official code.
}
\label{supp:tab:qwen25_vl_7b}
\vspace{-2mm}
\end{table*}

\subsection{Results on Video-LLaVA}
We evaluate PLD-Prune on video understanding tasks using Video-LLaVA-7B, as shown in Table~\ref{supp:tab:video_llava}. Following the Video-LLaVA evaluation protocol~\cite{lin2023video}, we use the released prompt and scoring procedure, with \texttt{gpt-4o-mini} as the evaluator for all methods. We report both accuracy and GPT-evaluated scores to assess answer correctness and quality. With a 75\% video-token reduction rate, PLD-Prune remains close to the full-token model and slightly improves several metrics. It achieves the best result among training-free pruning methods on five of eight metrics, including TGIF accuracy, both MSVD metrics, and both MSRVTT metrics, while ranking second on the remaining three. Compared with VScan, PLD-Prune improves MSVD accuracy from 55.6 to 57.9 and MSRVTT accuracy from 41.1 to 42.1, suggesting better preservation of evidence useful for video understanding. These results support the applicability of PLD-Prune to video understanding, where multi-frame inputs introduce substantial visual-token redundancy.

\begin{table*}[bht!]
\centering
\small
\setlength{\tabcolsep}{3.0pt}
\renewcommand{\arraystretch}{1.20}

\begin{tabular*}{\textwidth}{@{\extracolsep{\fill}}lcccccccccccc@{}}
\Xhline{1pt}
\multirow{2}{*}{\textbf{Method}}
& \multicolumn{5}{c}{\textbf{General Visual Understanding}}
& \multicolumn{6}{c}{\textbf{Comprehensive Reasoning \& Robustness}}
& \multirow{2}{*}{\textbf{\makecell{\textbf{Theor.}\\\textbf{FLOPs (T)}}}} \\
\cmidrule(lr){2-6}
\cmidrule(lr){7-12}

& \textbf{RWQA}
& \textbf{VQA}$^{\text{Text}}$
& \textbf{AI2D}
& \textbf{VSR}
& \textbf{Avg.}
& \textbf{MMB}
& \textbf{MME}
& \textbf{POPE}
& \textbf{HallB}
& \textbf{SQA}$^{\text{IMG}}$
& \textbf{Avg.}
& \\
\Xhline{1pt}

\rowcolor{lightgray}
\multicolumn{13}{c}{\textit{Upper Bound, 100\% Visual Tokens}} \\

Vanilla
& 65.4
& 78.4
& 82.4
& 79.5
& 100.0\%
& 83.7
& 2389.4
& 88.6
& 54.5
& 89.2
& 100.0\%
& 2.029 \\
\hline

\rowcolor{lightgray}
\multicolumn{13}{c}{\textit{Retain 60\% Visual Tokens}} \\

FastV$^\dagger$
& 62.0
& 71.3
& 78.2
& 78.0
& 94.7\%
& 81.9
& 2285.4
& 87.2
& 53.1
& 84.1
& 96.7\%
& 1.208 \\
\hline

PyramidDrop$^\dagger$
& 63.0
& 72.6
& 78.4
& 78.3
& 95.6\%
& 82.3
& 2305.7
& 86.7
& 53.0
& 82.9
& 96.6\%
& 1.208 \\
\hline

VisionZip$^\dagger$
& 63.6
& 74.8
& 79.2
& 79.1
& 97.1\%
& 82.7
& 2254.6
& 86.4
& 54.0
& 84.7
& 96.9\%
& 1.208 \\
\hline

VScan$^\dagger$
& 64.0
& 73.1
& 79.5
& 78.7
& 96.6\%
& 83.2
& 2318.9
& 87.4
& 54.9
& 84.3
& 98.1\%
& 1.208 \\
\hline

\textbf{Ours}
& \textbf{64.8}
& \textbf{75.2}
& \textbf{80.3}
& \textbf{80.2}
& \textbf{98.3\%}
& \textbf{83.3}
& \textbf{2359.8}
& \textbf{88.7}
& \textbf{55.2}
& \textbf{86.7}
& \textbf{99.4\%}
& 1.208 \\
\hline

\rowcolor{lightgray}
\multicolumn{13}{c}{\textit{Retain 40\% Visual Tokens}} \\

FastV$^\dagger$
& 61.2
& 66.8
& 75.6
& 78.3
& 92.3\%
& 80.9
& 2148.2
& 85.5
& 51.5
& 82.7
& 94.1\%
& 0.804 \\
\hline

PyramidDrop$^\dagger$
& 61.4
& 68.4
& 74.7
& 77.6
& 92.3\%
& 81.3
& 2138.7
& 86.9
& 52.5
& 80.3
& 94.2\%
& 0.804 \\
\hline

VisionZip$^\dagger$
& 62.1
& 69.7
& 75.4
& 78.8
& 93.6\%
& 81.6
& 2157.1
& 87.0
& 52.3
& 82.1
& 94.8\%
& 0.804 \\
\hline

VScan$^\dagger$
& 62.5
& 70.3
& 77.4
& 77.9
& 94.3\%
& \textbf{82.4}
& 2169.5
& \textbf{87.7}
& 52.1
& 82.2
& 95.2\%
& 0.804 \\
\hline

\textbf{Ours}
& \textbf{63.9}
& \textbf{72.4}
& \textbf{79.1}
& \textbf{79.1}
& \textbf{96.4\%}
& 81.3
& \textbf{2231.4}
& 87.6
& \textbf{54.2}
& \textbf{86.2}
& \textbf{97.1\%}
& 0.804 \\
\hline

\rowcolor{lightgray}
\multicolumn{13}{c}{\textit{Retain 20\% Visual Tokens}} \\

FastV$^\dagger$
& 52.8
& 62.5
& 69.7
& 73.0
& 84.2\%
& 76.8
& 1950.2
& 78.4
& 47.0
& 77.1
& 86.9\%
& 0.401 \\
\hline

PyramidDrop$^\dagger$
& 59.1
& 62.9
& 71.2
& 74.7
& 87.7\%
& 78.3
& 2117.6
& 84.9
& 48.5
& 77.4
& 90.8\%
& 0.401 \\
\hline

VisionZip$^\dagger$
& 58.3
& 64.5
& 70.7
& \textbf{76.0}
& 88.2\%
& 78.7
& 2074.3
& 86.6
& 48.2
& 78.9
& 91.1\%
& 0.401 \\
\hline

VScan$^\dagger$
& 60.0
& 64.3
& 72.6
& 75.5
& 89.2\%
& \textbf{79.8}
& 2132.4
& 87.3
& 50.7
& 80.0
& 93.2\%
& 0.401 \\
\hline

\textbf{Ours}
& \textbf{61.4}
& \textbf{66.4}
& \textbf{74.3}
& 75.8
& \textbf{91.0\%}
& 79.1
& \textbf{2150.3}
& \textbf{87.4}
& \textbf{50.9}
& \textbf{82.4}
& \textbf{93.8\%}
& 0.401 \\

\bottomrule
\end{tabular*}

\caption{
\textbf{Performance comparisons on InternVL3.5-8B under
different visual-token budgets.}
}
\label{supp:tab:internvl35_8b}
\vspace{-2mm}
\end{table*}

\begin{table*}[bht!]
\centering
\small
\setlength{\tabcolsep}{3.0pt}
\renewcommand{\arraystretch}{1.20}

\begin{tabular*}{\textwidth}{@{\extracolsep{\fill}}lcccccccccccc@{}}
\Xhline{1pt}
\multirow{2}{*}{\textbf{Method}}
& \multicolumn{5}{c}{\textbf{General Visual Understanding}}
& \multicolumn{6}{c}{\textbf{Comprehensive Reasoning \& Robustness}}
& \multirow{2}{*}{\textbf{\makecell{\textbf{Theor.}\\\textbf{FLOPs (T)}}}} \\
\cmidrule(lr){2-6}
\cmidrule(lr){7-12}

& \textbf{RWQA}
& \textbf{VQA}$^{\text{Text}}$
& \textbf{AI2D}
& \textbf{VSR}
& \textbf{Avg.}
& \textbf{MMB}
& \textbf{MME}
& \textbf{POPE}
& \textbf{HallB}
& \textbf{SQA}$^{\text{IMG}}$
& \textbf{Avg.}
& \\
\Xhline{1pt}

\rowcolor{lightgray}
\multicolumn{13}{c}{\textit{Upper Bound, 100\% Visual Tokens}} \\

Vanilla
& 68.7
& 79.8
& 84.4
& 86.8
& 100.0\%
& 85.4
& 2418.6
& 88.2
& 61.5
& 91.1
& 100.0\%
& 45.022 \\
\hline

\rowcolor{lightgray}
\multicolumn{13}{c}{\textit{Retain 60\% Visual Tokens}} \\

VisionZip$^\dagger$
& 67.5
& 73.6
& \textbf{82.6}
& 86.5
& 97.0\%
& 83.1
& 2326.8
& 87.2
& 61.4
& 89.0
& 98.0\%
& 26.728 \\
\hline

VScan$^\dagger$
& 64.2
& 73.1
& 81.7
& 86.4
& 95.3\%
& \textbf{84.8}
& 2410.9
& \textbf{88.3}
& 61.0
& 89.7
& 99.3\%
& 26.728 \\
\hline

\textbf{Ours}
& \textbf{72.2}
& \textbf{75.8}
& 81.9
& \textbf{87.1}
& \textbf{99.4\%}
& \textbf{84.8}
& \textbf{2449.5}
& \textbf{88.3}
& \textbf{61.8}
& \textbf{92.6}
& \textbf{100.6\%}
& 26.728 \\
\hline

\rowcolor{lightgray}
\multicolumn{13}{c}{\textit{Retain 40\% Visual Tokens}} \\

VisionZip$^\dagger$
& 62.8
& 70.4
& 78.1
& 84.6
& 92.4\%
& 83.0
& 2236.2
& 87.0
& 58.9
& 87.0
& 95.9\%
& 17.731 \\
\hline

VScan$^\dagger$
& 67.6
& 72.3
& \textbf{80.8}
& 85.9
& 95.9\%
& 83.8
& 2298.5
& 88.1
& \textbf{60.7}
& 88.5
& 97.8\%
& 17.731 \\
\hline

\textbf{Ours}
& \textbf{70.1}
& \textbf{74.3}
& 79.3
& \textbf{86.4}
& \textbf{97.2\%}
& \textbf{84.2}
& \textbf{2369.9}
& \textbf{88.3}
& 58.4
& \textbf{92.1}
& \textbf{98.6\%}
& 17.731 \\
\hline

\rowcolor{lightgray}
\multicolumn{13}{c}{\textit{Retain 20\% Visual Tokens}} \\

VisionZip$^\dagger$
& 60.3
& 67.6
& 74.1
& 82.9
& 88.9\%
& 81.0
& 2012.6
& \textbf{85.8}
& \textbf{56.0}
& 84.0
& 91.7\%
& 8.821 \\
\hline

VScan$^\dagger$
& \textbf{65.9}
& 68.4
& 75.0
& 82.4
& 91.4\%
& \textbf{81.9}
& 2171.3
& 85.6
& 53.1
& 86.7
& 92.8\%
& 8.821 \\
\hline

\textbf{Ours}
& 64.3
& \textbf{70.2}
& \textbf{77.2}
& \textbf{83.6}
& \textbf{92.3\%}
& 81.3
& \textbf{2175.6}
& 85.5
& 53.5
& \textbf{89.3}
& \textbf{93.4\%}
& 8.821 \\

\bottomrule
\end{tabular*}

\caption{
\textbf{Performance comparisons on Qwen3-VL-32B under
different visual-token budgets.}
$^\dagger$ denotes results reproduced using the official
open-source code.
}
\label{supp:tab:qwen3_vl_32b}
\end{table*}

\subsection{Generalization across VLM Backbones}
We evaluate PLD-Prune on the Qwen2.5-VL-7B and InternVL3.5-8B backbones to assess its generalization across VLM families. As shown in Tables~\ref{supp:tab:qwen25_vl_7b} and~\ref{supp:tab:internvl35_8b}, PLD-Prune achieves the best category-level averages under all three visual-token budgets. On Qwen2.5-VL-7B, it remains close to the full-token model even with only 20\% of the visual tokens retained. Its reasoning and robustness performance also exceeds the full-token baseline at the 60\% and 40\% budgets, suggesting that removing low-contribution tokens can suppress distracting visual evidence.

\begin{table*}[bht!]
\centering
\small
\setlength{\tabcolsep}{5pt}
\renewcommand{\arraystretch}{1.25}

\begin{tabular*}{\textwidth}
{@{\extracolsep{\fill}}lccccc@{}}
\Xhline{1pt}

\multirow{2}{*}{\textbf{Ranking}}
& \multicolumn{4}{c}{\textbf{First-Token $\Delta\log p$} $\uparrow$}
& \multirow{2}{*}{
\makecell{\textbf{First-Token}\\
\textbf{Flip (\%)}} $\uparrow$
} \\
\cmidrule(lr){2-5}

& \textbf{GQA}
& \textbf{VQA}$^{\text{Text}}$
& \textbf{POPE}
& \textbf{Avg.}
& \\

\Xhline{1pt}

\rowcolor{lightgray}
\multicolumn{6}{c}{
\textit{Mask Top 20\% of Candidate Visual Tokens}
} \\

PLD-Bottom
& 0.035
& 0.048
& 0.027
& 0.037
& 4.8 \\
\hline

Random
& 0.083
& 0.102
& 0.071
& 0.085
& 10.6 \\
\hline

Attention
& 0.146
& 0.183
& 0.128
& 0.152
& 18.9 \\
\hline

\textbf{PLD}
& \textbf{0.231}
& \textbf{0.286}
& \textbf{0.214}
& \textbf{0.244}
& \textbf{31.7} \\

\hline

\rowcolor{lightgray}
\multicolumn{6}{c}{
\textit{Mask Top 40\% of Candidate Visual Tokens}
} \\

PLD-Bottom
& 0.081
& 0.109
& 0.069
& 0.086
& 11.9 \\
\hline

Random
& 0.171
& 0.214
& 0.148
& 0.178
& 23.8 \\
\hline

Attention
& 0.293
& 0.356
& 0.264
& 0.304
& 40.6 \\
\hline

\textbf{PLD}
& \textbf{0.462}
& \textbf{0.538}
& \textbf{0.431}
& \textbf{0.477}
& \textbf{58.4} \\

\bottomrule
\end{tabular*}

\caption{\textbf{Perturbation-based faithfulness evaluation
on LLaVA-1.5-7B.}
We report the decrease in log probability of the model's original first-token prediction after masking ranked visual tokens in subsequent decoder layers. First-Token Flip is the percentage of samples whose final-layer top-1 first-token prediction changes relative to the unmasked model, macro-averaged over GQA, TextVQA, and POPE. Higher values indicate greater token influence. Random results are averaged over three seeds.}
\label{supp:tab:pld_faithfulness}
\end{table*}

Although InternVL3.5-8B is more sensitive to aggressive compression, PLD-Prune achieves the strongest category-level averages, showing that its attribution signal remains effective across different visual encoding and multimodal fusion designs. The improvements are most consistent on MME, RWQA, AI2D, HallB, and ScienceQA-IMG, whereas larger performance differences are observed on TextVQA, MMB, POPE, and VSR. This indicates that OCR details, broad visual coverage, hallucination robustness, and fine-grained spatial relations are more sensitive to severe token reduction. Overall, PLD-Prune generalizes effectively across VLM backbones, although the optimal compression strength depends on how each model integrates visual evidence.

\subsection{Scaling to Larger VLMs}
We further evaluate PLD-Prune on the Qwen3-VL-32B backbone to examine whether its effectiveness scales to larger VLMs. The LLM of Qwen3-VL-32B contains 64 decoder layers, and we apply PLD at layer 40. This middle-to-late layer provides a stable intermediate prediction while leaving the remaining decoder layers to benefit from visual-token reduction. As shown in Table~\ref{supp:tab:qwen3_vl_32b}, retaining 60\% of the visual tokens preserves 99.4\% of the full-token performance on general visual understanding and 100.6\% on comprehensive reasoning and robustness. Meanwhile, the theoretical prefill FLOPs decrease from 45.022T to 26.728T. The strong results on MME, RWQA, TextVQA, ScienceQA-IMG, and VSR indicate that the pseudo-label direction remains informative even in a deeper and larger decoder, allowing PLD-Prune to preserve evidence required for perception, OCR, real-world understanding, and spatial reasoning.

The results under smaller token budgets reveal that scaling the backbone does not eliminate visual-token redundancy, although the effect of aggressive pruning becomes more task-dependent. With 40\% of the visual tokens retained, PLD-Prune achieves 97.2\% and 98.6\% of the full-token performance in the two benchmark categories while reducing the prefill FLOPs to 17.731T. At the 20\% budget, it retains 92.3\% on general visual understanding and 93.4\% on reasoning and robustness, with only 8.821T prefill FLOPs.

Compared with VScan, PLD-Prune performs better on both category-level averages at all three budgets. In particular, its stronger performance on ScienceQA-IMG, AI2D, and VSR under aggressive compression suggests that answer-aware attribution is useful for preserving reasoning-critical evidence. Overall, these results show that PLD-Prune scales effectively to a 32B VLM and that its pseudo-label-based saliency signal remains reliable as both model size and decoder depth increase.

\subsection{Perturbation-Based Faithfulness}
We examine whether PLD assigns high scores to visual-token positions with stronger downstream influence on the model's prediction. At pruning layer $\ell$, we rank the candidate visual tokens using PLD, text-to-vision attention, random scores, or PLD scores in ascending order (PLD-Bottom). We then mask the top-$p\%$ visual tokens from the key-value states of decoder layers $\ell+1,\ldots,L$, where $p\in\{20,40\}$, while preserving the sequence layout and all preceding computation.

For each sample, we use the first answer token predicted with
the unmasked candidate set as the reference and measure the
decrease in its log probability after masking:
\begin{equation}
\begin{aligned}
\Delta_{p}^{(m)} = \frac{1}{N}\sum_{n=1}^{N}\Bigl[
 &\log p\bigl(y_n^{*}\mid\mathcal{X}_n\bigr)\\
 &-\log p\bigl(y_n^{*}\mid\mathcal{X}_n\setminus S_{n,p}^{(m)}\bigr)\Bigr],
\end{aligned}
\label{supp:eq:faithfulness_drop}
\end{equation}
where $S_{n,p}^{(m)}$ contains the top-$p\%$ visual tokens under ranking method $m$. We also report the first-token flip rate, defined as the percentage of samples whose final-layer top-1 first-token prediction changes after masking. Larger values indicate that the masked tokens exert stronger downstream influence on the model's prediction.

\begin{table}[bht!]
\centering
\small
\setlength{\tabcolsep}{5pt}
\renewcommand{\arraystretch}{1.16}

\begin{tabular*}{\columnwidth}{
@{\extracolsep{\fill}}lccc@{}}
\Xhline{1pt}

\textbf{Varied Component}
& \textbf{Layer}
& \textbf{MME}
& \textbf{POPE} \\

\Xhline{1pt}

\rowcolor{lightgray}
\multicolumn{4}{c}{
\textit{LLaVA-1.5-7B: 24-layer VE / 32-layer LLM}
} \\

\multirow{5}{*}{Shallow VE}
& 2
& 1728
& 85.6 \\
& \textbf{6}
& \textbf{1752}
& \textbf{86.4} \\
& 12
& 1746
& 86.1 \\
& 18
& 1737
& 85.8 \\
& 23
& 1739
& 85.4 \\
\hline

\multirow{5}{*}{PLD Layer}
& 11
& 1735
& 85.7 \\
& 15
& 1746
& 85.5 \\
& \textbf{19}
& \textbf{1752}
& \textbf{86.4} \\
& 23
& \textbf{1753}
& \textbf{86.4} \\
& 27
& 1750
& 86.3 \\

\Xhline{0.8pt}

\rowcolor{lightgray}
\multicolumn{4}{c}{
\textit{Qwen3-VL-8B: 27-layer VE / 36-layer LLM}
} \\

\multirow{5}{*}{Shallow VE}
& 3
& 2203.6
& 87.2 \\
& \textbf{9}
& \textbf{2226.8}
& \textbf{88.0} \\
& 15
& 2221.4
& 87.8 \\
& 21
& 2222.7
& 87.5 \\
& 26
& 2205.3
& 87.9 \\
\hline

\multirow{5}{*}{PLD Layer}
& 19
& 2010.6
& 86.8 \\
& 23
& 2101.5
& 87.4 \\
& \textbf{27}
& \textbf{2226.8}
& \textbf{88.0} \\
& 31
& \textbf{2230.4}
& \textbf{88.0} \\
& 35
& 2225.9
& 87.9 \\

\Xhline{1pt}
\end{tabular*}

\caption{\textbf{Sensitivity to layer selection across
different VLM backbones.}
We vary one layer at a time while fixing all other settings.
Default layers are shown in bold.}
\label{supp:tab:layer_sensitivity}
\vspace{-2mm}
\end{table}

As shown in Table~\ref{supp:tab:pld_faithfulness}, masking PLD-ranked tokens produces the largest log-probability decrease and first-token flip rate across all three benchmarks and both masking ratios. In contrast, masking PLD-Bottom tokens causes only minor changes. These results indicate that PLD more effectively identifies visual-token positions whose masking strongly perturbs the model's first-token prediction than text-to-vision attention and random ranking.

\subsection{Sensitivity to Layer Selection}
We further examine the sensitivity of PLD-Prune to the
shallow VE layer and the decoder layer used for PLD. We vary
one layer at a time while fixing all other settings. As shown
in Table~\ref{supp:tab:layer_sensitivity}, shallow VE layers
generally provide more effective local saliency cues than
middle or deep VE layers, supporting the use of layers 6 and
9 for LLaVA-1.5-7B and Qwen3-VL-8B, respectively.

For the PLD layer, performance improves from earlier decoder
layers and remains close to the best result after entering the
middle-to-late region. This trend is consistent with the
layer-wise prediction agreement in
Fig.~\ref{fig:layer_consistency} in the main paper, where intermediate
predictions gradually stabilize with decoder depth. We
therefore select the earliest layer within the stable region,
namely layer 19 for LLaVA-1.5-7B and layer 27 for
Qwen3-VL-8B. Although a later layer, such as layer 31 on
Qwen3-VL-8B, may yield slightly better performance, applying
PLD earlier allows token reduction to benefit more subsequent
decoder layers, providing a better balance between accuracy
and computational efficiency.

\begin{table}[bht!]
\centering
\small
\setlength{\tabcolsep}{5pt}
\renewcommand{\arraystretch}{1.16}

\begin{tabular*}{\columnwidth}{
@{\extracolsep{\fill}}lcccc@{}}
\Xhline{1pt}
\textbf{Candidate Selection}
& \textbf{Small}
& \textbf{Medium}
& \textbf{Large}
& \textbf{Overall} \\
\Xhline{1pt}

Random
& 16.7
& 16.7
& 16.7
& 16.7 \\
\hline

VScan
& 27.8
& 32.4
& 34.6
& 31.6 \\
\hline

SRA
& 31.9
& 36.0
& 36.5
& 34.8 \\
\hline

\textbf{SRA+DEC}
& \textbf{39.4}
& \textbf{41.5}
& \textbf{39.7}
& \textbf{40.2} \\

\Xhline{1pt}
\end{tabular*}

\caption{\textbf{Candidate recall of query-relevant visual
evidence on RefCOCO val.}
All methods retain the same candidate budget of 96 out of
576 visual tokens before LLM-side pruning. Recall measures
the proportion of visual patches covered by the ground-truth
referring-object bounding box that are preserved in the
candidate set.}
\label{supp:tab:candidate_recall}
\end{table}

\subsection{Candidate Recall of Query-Relevant Evidence}
Since visual tokens removed during VE-side selection cannot be recovered by PLD, we evaluate whether the candidate set preserves the referred object on RefCOCO val. We map each ground-truth bounding box to visual patches and measure the proportion retained under the same candidate budget of 96 out of 576 tokens. Following the COCO convention, objects are categorized as small, medium, and large when their areas satisfy $A<32^2$, $32^2\leq A<96^2$, and $A\geq96^2$, respectively.

As shown in Table~\ref{supp:tab:candidate_recall}, VScan and SRA retain more target-region patches than random selection, while adding DEC improves recall across all object sizes. Because recall is normalized by the number of patches inside each ground-truth box, larger objects do not necessarily yield higher recall under a fixed global budget. SRA+DEC nevertheless provides stronger coverage across all object-size groups.

\subsection{Interpretation of the Pseudo-Label Direction}
Following a logit-lens view, PLD decodes the hidden state at the answer-start position through the frozen prediction head and uses the top-1 intermediate next-token prediction as a pseudo-label. This pseudo-label provides the earliest query-conditioned prediction signal available during prefill. Although it does not encode the complete semantics of a multi-token answer, it provides the current prediction direction needed to identify visual evidence that supports subsequent generation. A sequence-level direction would require future answer tokens obtained through additional autoregressive decoding or teacher-forced passes, whereas PLD derives its direction within the same prefill pass.

The corresponding unembedding vector defines the projection direction used by PLD. By projecting the cumulative direct self-attention contribution routed through each visual-token position onto this direction, PLD measures each position's source-routed direct logit support along the current pseudo-label direction. This score is a source-position-level algebraic term rather than a complete or causal attribution to the corresponding input patch. Accordingly, answer-aware here specifically refers to prediction-conditioned selection based on the model's current pseudo-label direction, rather than selection based only on visual saliency or text-to-vision attention.

\begin{figure*}[bht!]
\centering
\includegraphics[width=\textwidth]{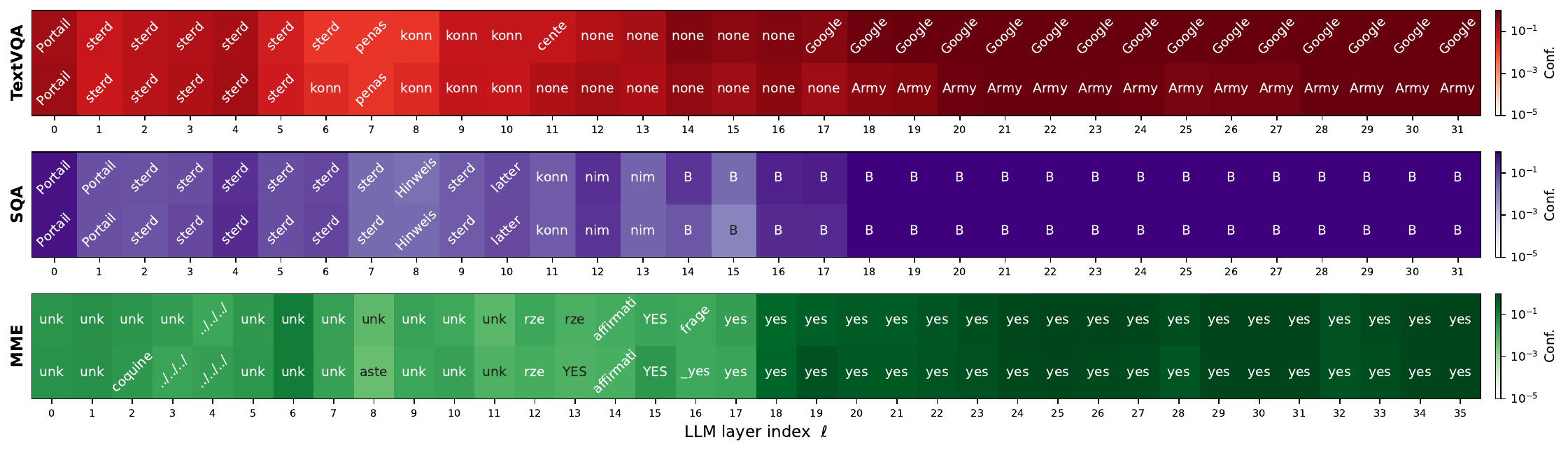}
\caption{ \textbf{Layer-wise visualization of next-token predictions derived from the output hidden states of each LLM layer.} Each row is a representative sample; color intensity encodes the confidence of the displayed top-1 token. From top to bottom: LLaVA-NeXT-7B on TextVQA and ScienceQA-IMG, and Qwen3-VL-8B on MME. }
\label{supp:fig:motivation_case}
\vspace{-3mm}
\end{figure*}

The top-1 pseudo-label thus acts as a compact online prediction anchor for visual-token pruning. As shown in Fig.~\ref{supp:fig:motivation_case}, intermediate next-token predictions become increasingly consistent with the final-layer next-token prediction in middle-to-late decoder layers, while Table~\ref{supp:tab:layer_sensitivity} shows stable pruning performance across this region. Table~\ref{supp:tab:pld_score_ablation} further shows that the proposed top-1-based score outperforms the contrastive variant incorporating the second-ranked token, while Table~\ref{supp:tab:pld_faithfulness} shows that masking highly ranked tokens causes larger drops in the log probability of the originally predicted first token. Together with the downstream-task results, these findings support the effectiveness of the first-token direction as an online prediction-conditioned signal for visual-token pruning.

\begin{table}[bht!]
\centering
\small
\setlength{\tabcolsep}{4.0pt}
\renewcommand{\arraystretch}{1.18}

\begin{minipage}{0.98\columnwidth}
\footnotesize
\textit{Note:} SRA, DEC, and PLD denote Salient Region
Anchoring, Diverse Evidence Complementation, and
Pseudo-label Logit Decomposition, respectively.
\end{minipage}
\vspace{2mm}

\begin{tabular*}{\columnwidth}{
@{\extracolsep{\fill}}lccccc@{}}
\Xhline{1pt}

\multirow{2}{*}{\textbf{Variant}}
& \multicolumn{3}{c}{\textbf{Components}}
& \multicolumn{2}{c}{\textbf{Performance}} \\
\cmidrule(lr){2-4}
\cmidrule(lr){5-6}

& \textbf{SRA}
& \textbf{DEC}
& \textbf{PLD}
& \textbf{MME}
& \textbf{POPE} \\

\Xhline{1pt}

\textbf{Ours}
& \checkmark
& \checkmark
& \checkmark
& \textbf{2226.8}
& \textbf{88.0} \\

w/o SRA
& -
& \checkmark
& \checkmark
& 2164.6\textsubscript{
\textcolor[HTML]{D63031}{\textbf{-62.2}}}
& 83.9\textsubscript{
\textcolor[HTML]{D63031}{\textbf{-4.1}}} \\

w/o DEC
& \checkmark
& -
& \checkmark
& 2191.3\textsubscript{
\textcolor[HTML]{D63031}{\textbf{-35.5}}}
& 85.4\textsubscript{
\textcolor[HTML]{D63031}{\textbf{-2.6}}} \\

w/o PLD
& \checkmark
& \checkmark
& -
& 2128.7\textsubscript{
\textcolor[HTML]{D63031}{\textbf{-98.1}}}
& 82.6\textsubscript{
\textcolor[HTML]{D63031}{\textbf{-5.4}}} \\

\bottomrule
\end{tabular*}

\caption{\textbf{Additional ablation results on Qwen3-VL-8B.}
All variants retain 20\% of the visual tokens on average.}
\label{supp:tab:qwen_component_ablation}
\vspace{-3mm}
\end{table}

\subsection{Supplementary Ablation on Qwen3-VL-8B}
The results are consistent with the main ablation. Removing SRA reduces MME and POPE by 62.2 and 4.1 points, respectively, highlighting the importance of spatially distributed evidence. Removing DEC causes smaller drops of 35.5 and 2.6 points, confirming the benefit of complementary evidence. Removing PLD yields the largest drops, reducing MME by 98.1 points and POPE by 5.4 points. Combining all three components achieves the best performance on Qwen3-VL-8B in this setting.

\subsection{Design Choice of the PLD Score} As shown in Table~\ref{supp:tab:pld_score_ablation}, the positive source-wise contribution achieves the best overall performance. The absolute variant treats supporting and opposing contributions equally and performs substantially worse. Although the contrastive variant achieves the best POPE score, it performs worse on the other benchmarks, while the signed variant remains competitive but has a lower average score. These results support using the positive component of the source-wise contribution as the default PLD saliency score.

\begin{table}[bht!]
\centering
\small
\setlength{\tabcolsep}{3.5pt}
\renewcommand{\arraystretch}{1.16}

\begin{tabular*}{\columnwidth}{
@{\extracolsep{\fill}}lccccc@{}}
\Xhline{1pt}
\textbf{Score Design}
& \textbf{GQA}
& \textbf{TextVQA}
& \textbf{MME}
& \textbf{POPE}
& \textbf{Avg.} \\
\Xhline{1pt}

Absolute
& 55.6
& 54.8
& 1658
& 82.7
& 92.3\% \\
\hline

Contrastive
& 57.2
& 55.7
& 1709
& \textbf{86.7}
& 95.2\% \\
\hline

Signed
& 58.1
& 56.9
& 1738
& 85.9
& 96.2\% \\
\hline

\textbf{Positive (Ours)}
& \textbf{58.5}
& \textbf{57.2}
& \textbf{1752}
& 86.4
& \textbf{96.9\%} \\

\Xhline{1pt}
\end{tabular*}

\caption{\textbf{Ablation of PLD saliency score designs on
LLaVA-1.5-7B.}
All variants retain 64 visual tokens. Absolute uses
$|c_i(\hat{y})|$, Contrastive uses
$[c_i(\hat{y})-c_i(y^{(2)})]_+$, Signed directly uses
$c_i(\hat{y})$, and Positive uses $[c_i(\hat{y})]_+$.
Avg. reports the mean performance relative to the
full-token model.}
\label{supp:tab:pld_score_ablation}
\end{table}

\begin{figure*}[bht!]
\centering
\includegraphics[width=\textwidth]{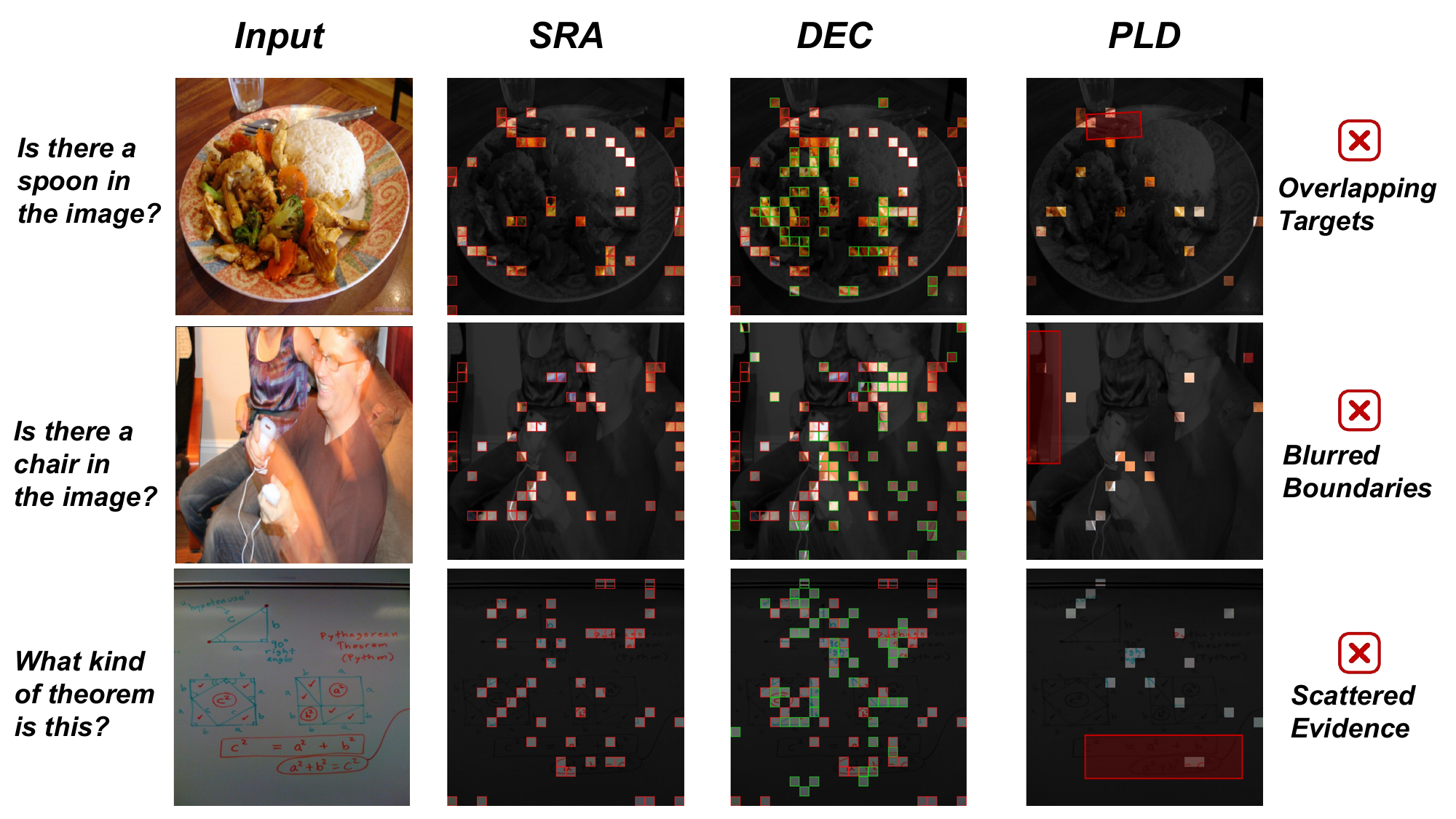}
\caption{\textbf{Representative failure cases of PLD-Prune under aggressive visual-token compression.}}
\label{supp:fig:failure_cases}
\vspace{-3mm}
\end{figure*}

\subsection{Qualitative Analysis of Layer-wise Predictions} \noindent To complement the quantitative layer-wise agreement analysis in the main paper, we visualize the top-1 next-token prediction decoded from each decoder layer for two representative samples from each VLM. Each cell shows the predicted token, with color intensity indicating its prediction confidence. As shown in Fig.~\ref{supp:fig:motivation_case}, shallow layers often produce low-confidence and unstable tokens, whereas the predictions become increasingly stable and eventually match the final-layer output in middle-to-late layers. Prediction trajectories may undergo several intermediate transitions, and the onset of stabilization varies across models and samples. These examples complement the aggregate agreement results in the main paper and provide qualitative support for obtaining the pseudo-label direction from middle-to-late decoder layers.

\section{Qualitative Results across VLM Backbones}
\begin{figure*}[bht!]
\centering
\includegraphics[width=\textwidth,height=0.88\textheight,keepaspectratio]{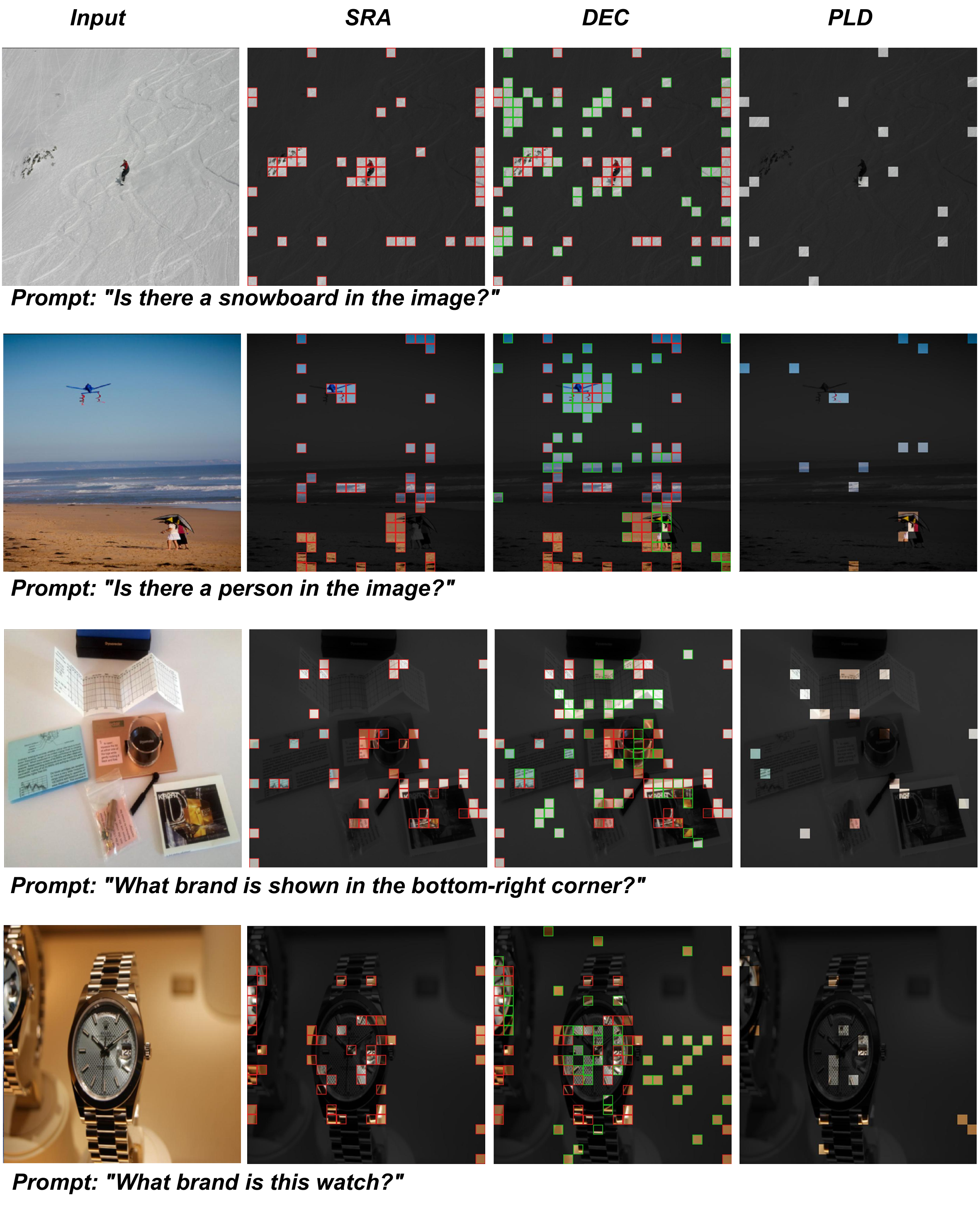}
\caption{\textbf{Visualization of visual-token selection by PLD-Prune on LLaVA-1.5-7B.}}
\label{supp:fig:qual_llava15}
\end{figure*}

\begin{figure*}[bht!]
\centering
\includegraphics[width=\textwidth,height=0.88\textheight,keepaspectratio]{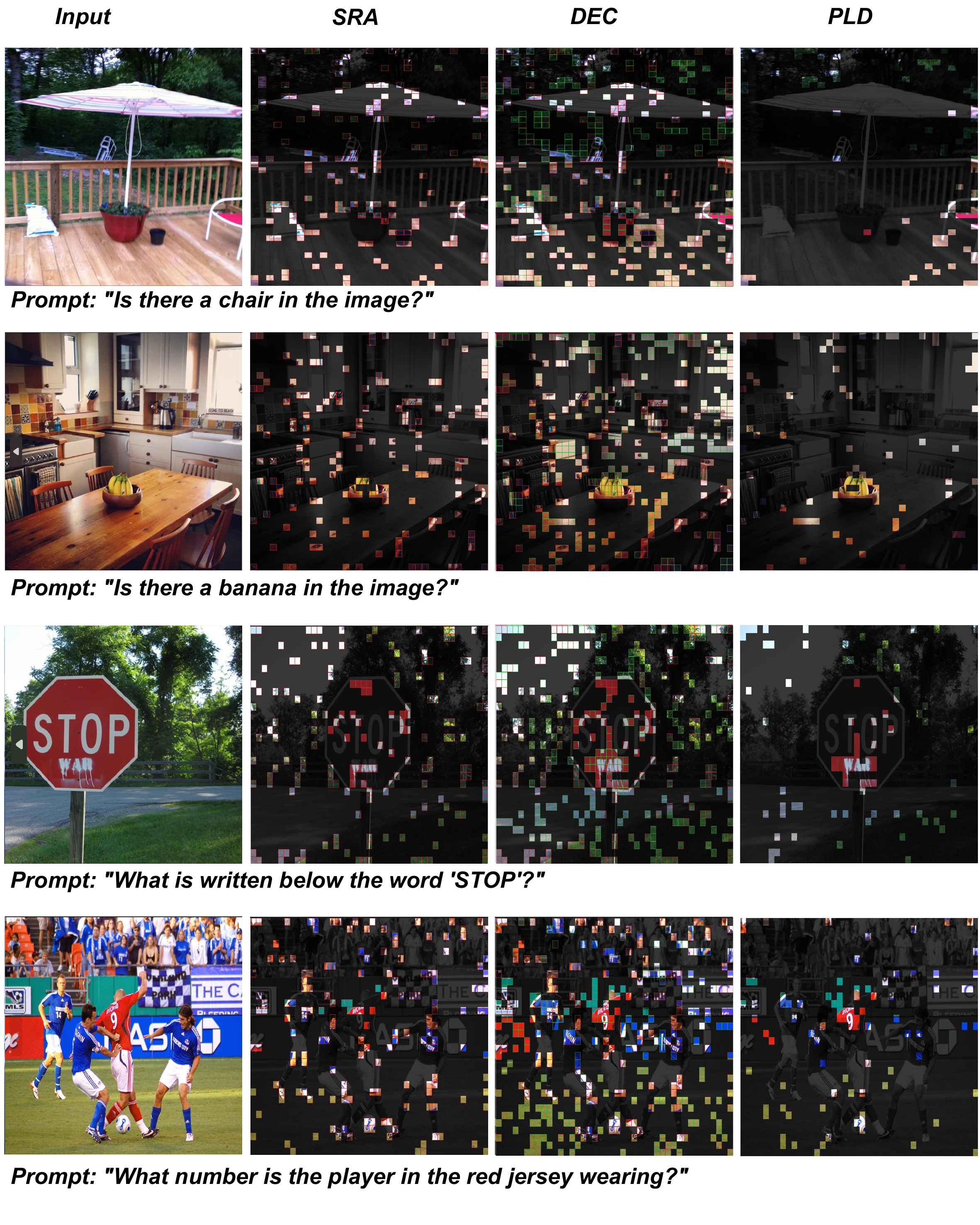}
\caption{\textbf{Visualization of visual-token selection by PLD-Prune on Qwen3-VL-8B.}}
\label{supp:fig:qual_qwen3vl8b}
\end{figure*}

\begin{figure*}[bht!]
\centering
\includegraphics[width=\textwidth,height=0.88\textheight,keepaspectratio]{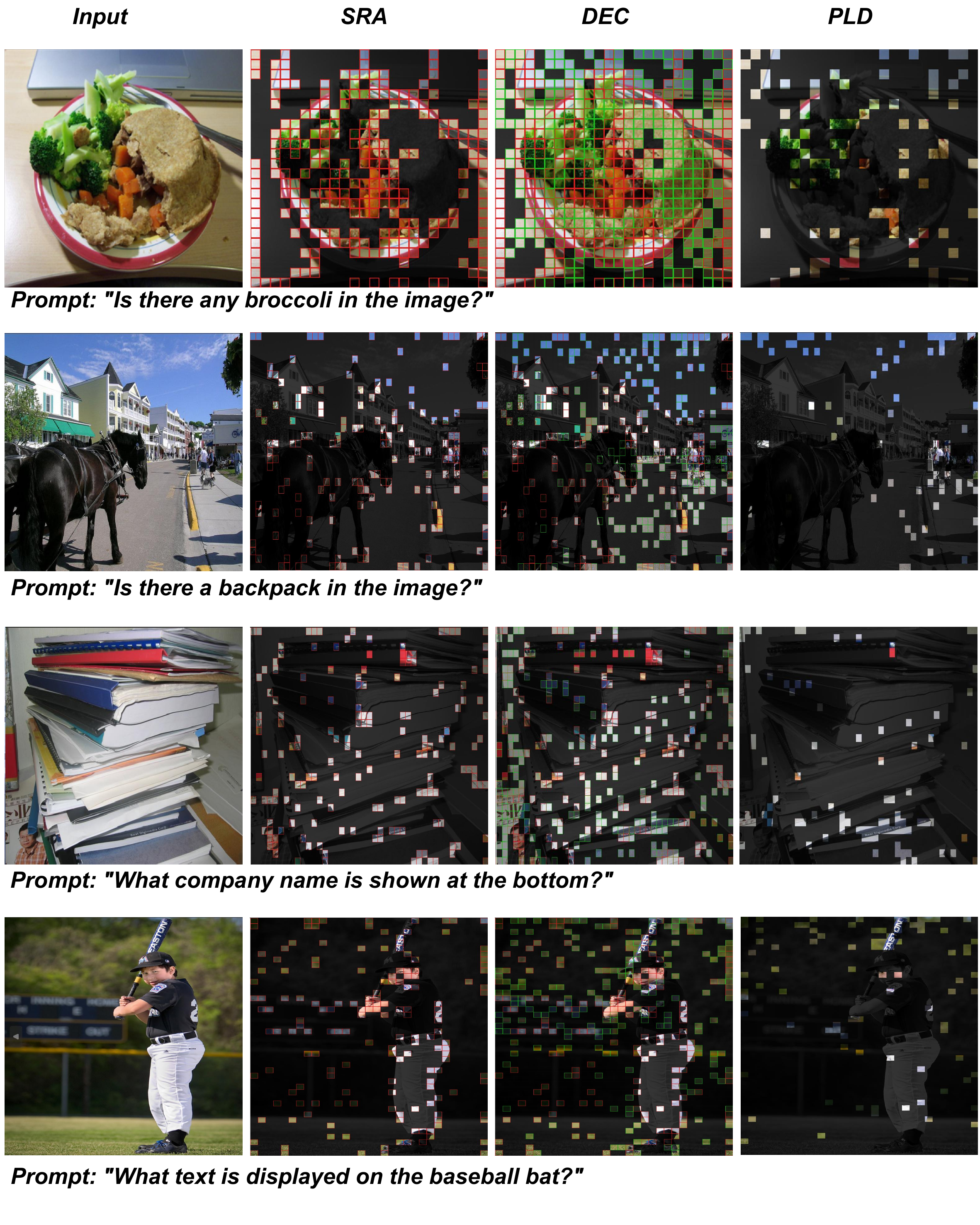}
\caption{\textbf{Visualization of visual-token selection by PLD-Prune on LLaVA-NeXT-7B.}}
\label{supp:fig:qual_llavanext}
\end{figure*}

\begin{figure*}[bht!]
\centering
\includegraphics[width=\textwidth,height=0.88\textheight,keepaspectratio]{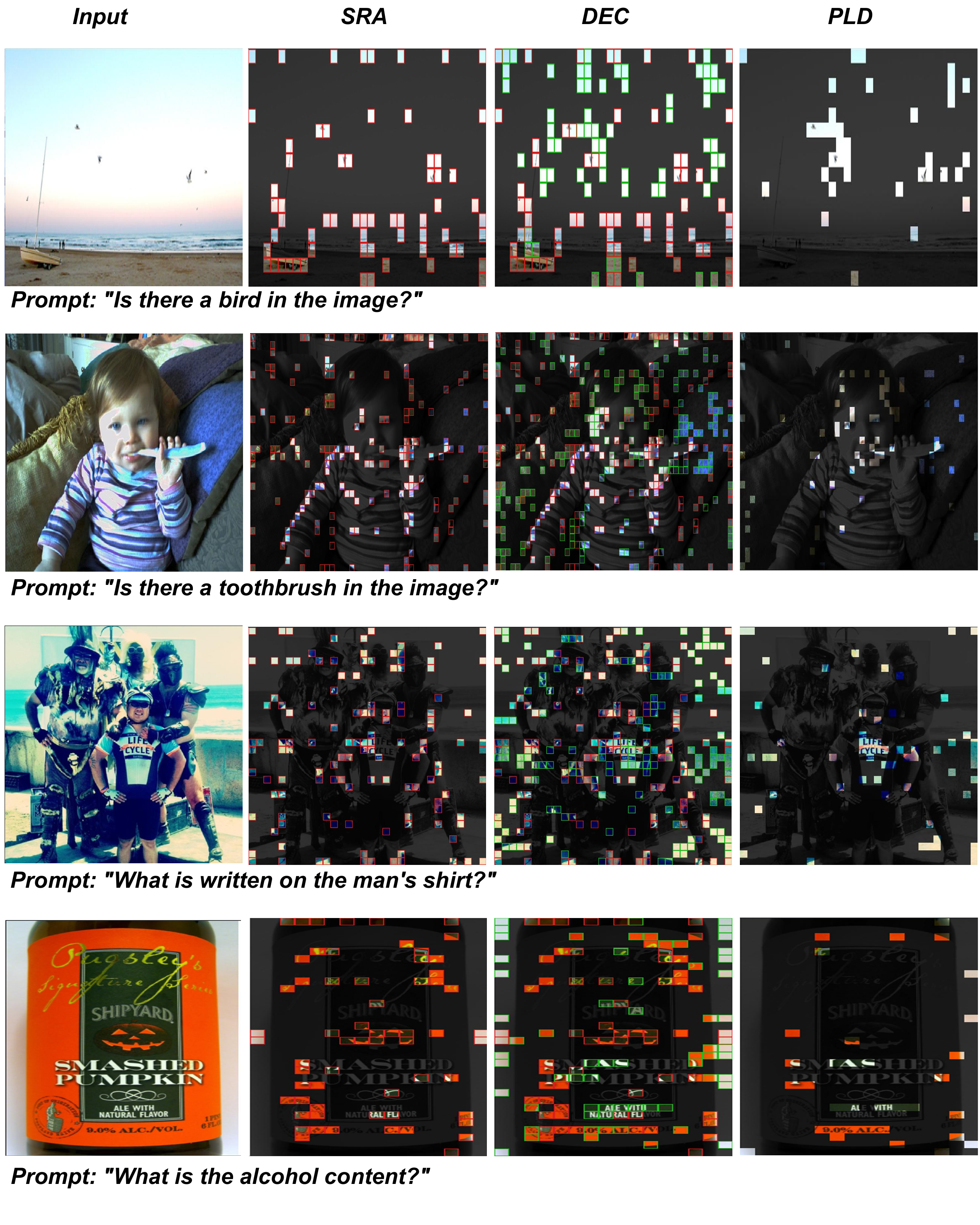}
\caption{\textbf{Visualization of visual-token selection by PLD-Prune on InternVL3.5-8B.}}
\label{supp:fig:qual_internvl35}
\end{figure*}

The qualitative results in Fig.~\ref{supp:fig:qual_llava15}--\ref{supp:fig:qual_internvl35} show how PLD-Prune transforms dense visual tokens into compact, query-dependent evidence across four VLM backbones. SRA anchors salient tokens across spatial regions, preventing the candidate set from collapsing onto a few areas. DEC broadens the candidate pool with feature-distinct tokens that recover small objects, boundaries, and textual cues weakly captured by shallow-layer attention. Its denser token distribution is therefore expected before final pruning.

PLD then re-evaluates the candidates by their contributions to the pseudo-label logit and removes visually salient but answer-irrelevant evidence. For object-existence questions involving a snowboard, banana, bird, or toothbrush, the final tokens focus on the queried object or regions needed to verify its absence. For OCR and fine-grained recognition, PLD preserves jersey numbers, product labels, brand names, and numerical text while suppressing unrelated backgrounds. Although DEC may introduce broadly distributed tokens, PLD reduces them to a sparse set aligned with the prediction. Overall, SRA preserves spatial coverage, DEC improves evidence recall and diversity, and PLD performs answer-aware selection. Their consistent behavior across LLaVA-1.5-7B, Qwen3-VL-8B, LLaVA-NeXT-7B, and InternVL3.5-8B supports the applicability of the proposed mechanism across visual encoders and multimodal architectures.

\section{Failure Cases}
Figure~\ref{supp:fig:failure_cases} shows three representative
failure modes of PLD-Prune under aggressive visual-token
compression.

\textbf{Limited Target Evidence.}
Small or elongated objects often occupy only a few visual patches, and their features can be diluted by visually similar nearby objects and background regions. In the spoon example, the target overlaps with other utensils and food, leaving only limited local evidence after the final selection.

\textbf{Ambiguous Target Boundaries.}
When a target is heavily occluded by a salient foreground object with similar color or texture, its structure can be difficult to separate from the surrounding regions. In the chair example, the final selection favors the more salient person and preserves insufficient structural evidence for the chair.

\textbf{Fragmented Evidence.}
Formula and diagram understanding often depends on multiple contiguous or related visual regions. In the whiteboard example, many patches have similar appearance, while the informative content is carried by sparse lines, symbols, and characters. Independent token ranking may therefore retain disconnected fragments rather than a complete equation or diagram.

These failures occur mainly under very low token budgets, suggesting that scale-aware selection, local continuity, and structure-preserving constraints could further improve robustness during aggressive compression.

\bigskip
\clearpage

\end{document}